\documentclass[letterpaper]{article} %
\usepackage[preprint]{aaai2027}  %
\usepackage[hyphens]{url}  %
\usepackage{graphicx} %
\usepackage{natbib}  %
\usepackage{caption} %
\usepackage{algorithm}
\usepackage{algorithmic}

\usepackage{newfloat}
\usepackage{listings}
\DeclareCaptionStyle{ruled}{labelfont=normalfont,labelsep=colon,strut=off} %
\floatstyle{ruled}
\newfloat{listing}{tb}{lst}{}
\floatname{listing}{Listing}

\usepackage{booktabs}

\usepackage{etoolbox}
\newcommand{\appsymb}{\ensuremath{\bigstar}}

\newcommand{\appref}[1]{{\appsymb}}

\newcommand{\appendixproof}[2]{%
  \gappto{\appendixProofText}
  {
    \subsection*{Proof of \Cref{#1}}\label{proof:#1}
    #2
  }
}

\title{%
Computing, or Even Approximating, Planning Width Is Hard, Really
}
\author {
    Andrzej Kaczmarczyk\textsuperscript{\rm 1}\equalcontrib,
    Šimon Schierreich\textsuperscript{\rm 1,\rm 2}\equalcontrib
}
\affiliations {
    \textsuperscript{\rm 1}AGH University, Kraków, Poland\\
    \textsuperscript{\rm 2}Czech Technical University in Prague, Prague,
    Czechia\\
    andrzej.kaczmarczyk@agh.edu.pl, schiesim@fit.cvut.cz
}

\usepackage{fancyvrb}
\begin{SaveVerbatim}[fontsize=\tiny]{fluffybox}
     .~~~.   .~~~.   .~~~.
  .~(     )~(     )~(     )~.
 ( ~    fluffy text here  ~  )
  `~(     )~(     )~(     )~'
     `~~~'   `~~~'   `~~~'
\end{SaveVerbatim}

\usepackage{xspace}
\usepackage{tabularx}
\usepackage{enumitem}

\usepackage{amsmath}
\usepackage{amssymb}
\usepackage{amsfonts}
\usepackage{amsthm}
\usepackage{mathtools}
\usepackage{nicefrac}

\usepackage{cleveref}

\usepackage{xcolor}
\definecolor{niceGrey}{HTML}{8C8C8C}

\usepackage{tikz}
\usetikzlibrary{positioning,backgrounds,arrows.meta}
\usepackage{pict2e}

\newenvironment{cblock}
  {\par\smallskip\centering}
  {\par\smallskip\ignorespacesafterend}

\newcommand{\N}{\ensuremath{\mathbb{N}}}
\newcommand{\No}{\ensuremath{\mathbb{N}_0}}

\newcommand{\STRInit}{\ensuremath{\mathcal{I}}}
\newcommand{\STRAtoms}{\ensuremath{\mathcal{F}}}
\newcommand{\STRActions}{\ensuremath{\mathcal{A}}}
\newcommand{\STRGoal}{\ensuremath{\mathcal{G}}}
\newcommand{\STRInstance}{\Pi}

\newcommand{\width}{\ensuremath{\omega}}
\newcommand{\length}{\ensuremath{\ell}}
\newcommand{\PARpre}{\ensuremath{|\mathsf{pre}|}}
\newcommand{\PARadd}{\ensuremath{|\mathsf{add}|}}
\newcommand{\PARdel}{\ensuremath{|\mathsf{del}|}}
\newcommand{\PARgoal}{\ensuremath{|\STRGoal|}}
\newcommand{\PARinit}{\ensuremath{|\STRInit|}}
\newcommand{\PARatoms}{\ensuremath{|\STRAtoms|}}

\newcommand{\instance}{\ensuremath{\mathcal{J}}}

\newtheorem{theorem}{Theorem}
\newtheorem{example}{Example}
\newtheorem{lemma}{Lemma}
\newtheorem{observation}{Observation}
\Crefname{observation}{Observation}{Observations}

\Crefname{corollary}{Corollary}{Corollaries}

\newcommand{\opentriangle}{%
  \raisebox{0.2pt}{\makebox[0.77778em]{%
    \setlength{\unitlength}{0.6em}%
    \linethickness{0.4pt}\roundjoin
    \begin{picture}(1,1)
    \polygon(0,0)(1,0)(1,1)
    \end{picture}%
  }}%
}\newenvironment{proofsketch}{\par
  \pushQED{\hfill \opentriangle}%
  \normalfont \topsep 12pt\relax
  \trivlist
  \item[\hskip\labelsep
        {\itshape Proof sketch.}]\ignorespaces
}{%
  \popQED\endtrivlist
}

\newcommand{\probName}[1]{\textsc{#1}\xspace}
\newcommand{\WIDTH}{\probName{Planning Width}}
\newcommand{\multicoloredIndependentSet}{\textsc{Multicolored Independent Set}}
\newcommand{\vertexCover}{\textsc{Vertex Cover}}

\newcommand{\defProblemQuestion}[3]{%
  \smallskip%
  \noindent%
  \begin{tabularx}{\linewidth}{lX}
	  \toprule
	  \multicolumn{2}{l}{#1} \\\midrule
	  \small\emph{Input:} & {} #2 \\
    \small\emph{Question:\hspace{-1em}} & #3 \\
	  \bottomrule
  \end{tabularx}%
  \smallskip%
}

\newcommand{\hittingSetProb}{\textsc{Hitting Set}}
\newcommand{\universe}{\ensuremath{\mathcal{U}}}
\newcommand{\subsetsFam}{\ensuremath{\mathcal{S}}}
\newcommand{\sset}{\ensuremath{S}}
\newcommand{\hSet}{\ensuremath{H}}

\newcommand{\Oh}[1]{{\mathcal{O}\mathopen{}\left(#1\right)}}

\NewDocumentCommand{\cc}{ O{} O{} m }{\mbox{%
    \expandafter\ifx\expandafter\relax\detokenize{#2}\relax\else{#2-}\fi%
    \ensuremath{\textnormal{\sffamily #3}}%
    \expandafter\ifx\expandafter\relax\detokenize{#1}\relax\else{-#1}\fi%
    }\xspace}
\newcommand{\DeclareComplexityLowerBound}[1]{%
  \expandafter\newcommand\csname #1\endcsname{\cc{#1}}%
  \expandafter\newcommand\csname #1h\endcsname{\cc[hard]{#1}}%
  \expandafter\newcommand\csname para#1h\endcsname{\cc[hard][para]{#1}}%
  \expandafter\newcommand\csname #1hness\endcsname{\cc[hardness]{#1}}%
  \expandafter\newcommand\csname #1c\endcsname{\cc[complete]{#1}}%
  \expandafter\newcommand\csname para#1c\endcsname{\cc[complete][para]{#1}}%
  \expandafter\newcommand\csname #1cness\endcsname{\cc[completeness]{#1}}%
}
\newcommand{\DeclareComplexityLowerBoundParam}[3][]{%
  \expandafter\newcommand\csname #2#1\endcsname[1][#3]{\cc{#2[##1]}}%
  \expandafter\newcommand\csname #2#1h\endcsname[1][#3]{\cc[hard]{#2[##1]}}%
  \expandafter\newcommand\csname #2#1hness\endcsname[1][#3]{\cc[hardness]{#2[##1]}}%
  \expandafter\newcommand\csname #2#1c\endcsname[1][#3]{\cc[complete]{#2[##1]}}%
  \expandafter\newcommand\csname #2#1cness\endcsname[1][#3]{\cc[completeness]{#2[##1]}}%
}
\newcommand{\DeclareComplexityUpperBound}[1]{
  \expandafter\newcommand\csname #1\endcsname{\cc{#1}}%
}

\newcommand{\clsP}{\cc{P}}
\DeclareComplexityLowerBound{NP}
\DeclareComplexityLowerBound{coNP}
\DeclareComplexityLowerBound{W}
\DeclareComplexityLowerBound{coW}
\DeclareComplexityLowerBoundParam[t]{W}{$t$}
\DeclareComplexityLowerBoundParam[one]{W}{$1$}
\DeclareComplexityLowerBoundParam[two]{W}{$2$}
\DeclareComplexityLowerBoundParam[one]{coW}{$1$}
\DeclareComplexityLowerBoundParam[two]{coW}{$2$}
\DeclareComplexityUpperBound{FPT}
\DeclareComplexityUpperBound{XP}
\DeclareComplexityLowerBound{PSPACE}

\begin{document}

\maketitle

\begin{abstract}
    Given an instance of a STRIPS planning problem, one can capture its difficulty for width-based search in a single number, its \emph{planning width}. Recently, Song et al. (ICAPS 2026) showed that deciding whether an instance has width at most~$\width$ is \PSPACEc in general, and~\coNPc for every fixed~$\width$. Yet they leave open whether instances closer to practice are easier, and specifically call for identifying islands of computational tractability and for algorithms that approximate width.
    We answer this call on both fronts. First, we use parameterized complexity to determine how hard computing width is under every combination of natural restrictions, such as bounds on the optimal plan length, the number of goal atoms, and the sizes of preconditions and effects. Second, we study how well width can be approximated. With few exceptions, neither approach overcomes the problem's intractability. In short, computing planning width is hard, really.
\end{abstract}

\section{Introduction}

A planning task specified in STRIPS is to move from some~\emph{initial state} to
a desired~\emph{goal state} by performing a series of~\emph{actions}\,---\,a
\emph{plan}. Specifically, the STRIPS planning model uses~\emph{atoms}, subsets
of which define states, and actions, which, provided their \emph{preconditions}
are satisfied, alter the state they act upon by~\emph{deleting}
and~\emph{adding} atoms.

One of the most influential measures of difficulty of a STRIPS planning task is \emph{planning width}~\cite{lip-gef:c:width-and-serialization-of-classical-planning-problems}. Roughly speaking, a STRIPS planning instance~\cite{fik-nil:j:strips-a-new-approach-to-the-application-of-theorem-proving-to-problem-solving} has width at most~$\width$ if there is a chain of sets of at most~$\width$ atoms each, that is, of Boolean facts describing a state, leading from the initial state to the goal, such that every optimal plan for one set extends, by a single action, to an optimal plan for the next one. Planning width has a direct algorithmic application, as the standard IW($\width$) algorithm solves every instance of width at most~$\width$ optimally in~$\Oh{mn^{2\width-1}}$ time, where $m$ is the number of actions and $n$ is the number of atoms~\cite{lip-gef:c:width-and-serialization-of-classical-planning-problems,bon-gef:j:general-policies-subgoal-structure-and-planning-width}. Moreover, planning width is often small in practice~\cite{lip-gef:c:width-and-serialization-of-classical-planning-problems}, and it is used in width-based planners such as SIW and BFWS~\cite{lip-gef:c:width-and-serialization-of-classical-planning-problems,lip-gef:c:best-first-width-search-exploration-and-exploitation-in-classical-planning}, in lifted planning~\cite{cor-sei:c:best-first-width-search-for-lifted-classical-planning}, and in generalized planning~\cite{bon-gef:j:general-policies-subgoal-structure-and-planning-width}. Knowing the width of a given instance is therefore very valuable, among other reasons, to decide which width-based planner to run on it~\cite{son-umb-hel-lip-sar:c:computing-planning-width}.

Recently, \citet{son-umb-hel-lip-sar:c:computing-planning-width} provided the first study of the computational complexity of planning width. In particular, they showed that deciding whether an instance has width at most~$\width$ is \PSPACEc when~$\width$ is part of the input, which makes it as hard as planning itself. Moreover, bounding the width does not help on its own, as the problem remains \coNPc for every fixed~$\width \geq 1$. These results, however, concern arbitrary instances and leave open which features of an instance make its width hard to compute. Is the problem easier for instances closer to those arising in practice, for example, those with short optimal plans, few goal atoms, or actions with few preconditions and effects? The authors themselves suggested exploring syntactic restrictions that may lead to tractability, as \citet{byl:j:the-computational-complexity-of-propositional-strips-planning} did for plan existence, and developing approximation algorithms.%

In this paper, we take up both suggestions. For the first, we use the framework
of \emph{parameterized complexity}~\citep{nie:b:invitation-to-fixed-parameter-algorithms,dow-fel:b:fundamentals-of-parameterized-complexity,cyg-fom-kow-lok-mar-pil-pil-sau:b:parameterized-algorithms}, 
which analyzes how the complexity of a problem depends on parameters of the input beyond its size. As parameters, we consider properties of the planning instance itself: the optimal plan length, the sizes of the initial state and the goal, the maximum numbers of preconditions, add effects, and delete effects of an action, and the numbers of atoms and actions, each alone and in all combinations with each other and with~$\width$. Parameterized complexity has proven useful, in particular for plan existence and optimal planning under restrictions on preconditions and effects~\cite{bac-che-jon-ord-sze:c:the-complexity-of-planning-revisited,kro-pfa-pic:c:parameterized-complexity-of-optimal-planning,bac-jon-ord-sze:j:a-complete-parameterized-complexity-analysis-of-bounded-planning}. 
For the second suggestion, we study approximation with worst-case guarantees, that is, polynomial-time algorithms that output a value within a guaranteed factor of the width on every instance. This differs from the approximations of width used in practical planning algorithms~\cite{sin-lip-ram-seg:c:approximate-novelty-search,ros-lip:c:count-based-novelty-exploration-in-classical-planning}, which come without such guarantees. Since the width of an unsolvable instance is~$\infty$, any approximation with a guaranteed factor would decide plan existence, which is \PSPACEc. Thus, we consider only solvable instances, so that our inapproximability results concern width itself rather than plan existence.

Our main result is a complete classification of the parameterized complexity of computing width for all combinations of these parameters, summarized in \Cref{fig:results}. The dividing lines are simple. Computing width is fixed-parameter tractable (\FPT; see \Cref{sec:parameterized-complexity} for a formal introduction to parameterized complexity) whenever the number of atoms or the number of actions is among the parameters. Otherwise, it is in \XP (but presumably not in~\FPT) exactly when the parameters bound both the width and the optimal plan length, possibly indirectly. In all remaining cases, the problem is \NPh or \coNPh already for constant parameter values. In particular, deciding whether the width is at most~$1$ remains \coNPh even for delete-free instances whose initial state and goal consist of a single atom each and whose actions have at most three preconditions and two add effects; the problem is \NPh already when the optimal plan length is~$2$, that is, for instances that are trivial to solve, and then \Wtwoh with respect to the width; and it stays \coWoneh even when parameterized by the width, the optimal plan length, the sizes of the initial state and the goal, and the numbers of preconditions and effects all together. For approximation, we show that even on solvable, delete-free instances, width cannot be approximated in polynomial time within a factor of~$\PARatoms^{1-\varepsilon}$ for any~$\varepsilon > 0$, unless $\clsP = \NP$. This is essentially tight, as a factor of~$\PARatoms$ is trivial.

\DeclareRobustCommand{\gridkey}[1]{{\setlength{\fboxsep}{0pt}\setlength{\fboxrule}{0.4pt}\raisebox{-0.2ex}{\fcolorbox{black}{#1}{\rule{0pt}{1.5ex}\rule{1.5ex}{0pt}}}}}
\definecolor{latHard}{HTML}{F6C6C2}
\definecolor{latXP}{HTML}{FDE3BD}
\definecolor{latXPtwo}{HTML}{F9B868}
\definecolor{latFPT}{HTML}{C6E8BD}
\definecolor{arrHard}{HTML}{B3261E}
\definecolor{arrXP}{HTML}{2E7D32}
\begin{figure}[t]
  \centering
  \begin{tikzpicture}[
      cell/.style={draw, minimum size=0.6cm, inner sep=0pt, line width=0.4pt},
      res/.style={cell, line width=1.1pt},
      ref/.style={font=\scriptsize, inner sep=0pt},
      head/.style={font=\footnotesize, inner sep=0pt},
      tip/.style={-{Stealth[length=1.4mm, width=1.1mm]}},
      hardarrow/.style={tip, draw=arrHard, line width=0.55pt},
      xparrow/.style={tip, draw=arrXP, line width=0.55pt},
    ]
    \node[cell, fill=latHard] at (0.340,-0.340) {};  %
    \node[cell, fill=latHard] at (1.020,-0.340) {};  %
    \node[cell, fill=latHard] at (1.700,-0.340) {};  %
    \node[cell, fill=latHard] at (2.380,-0.340) {};  %
    \node[cell, fill=latHard] at (0.340,-1.020) {};  %
    \node[cell, fill=latHard] at (1.020,-1.020) {};  %
    \node[cell, fill=latHard] at (1.700,-1.020) {};  %
    \node[cell, fill=latHard] at (2.380,-1.020) {};  %
    \node[cell, fill=latHard] at (0.340,-1.700) {};  %
    \node[cell, fill=latHard] at (1.020,-1.700) {};  %
    \node[cell, fill=latHard] at (1.700,-1.700) {};  %
    \node[cell, fill=latHard] at (2.380,-1.700) {};  %
    \node[cell, fill=latHard] at (0.340,-2.380) {};  %
    \node[cell, fill=latHard] at (1.020,-2.380) {};  %
    \node[cell, fill=latHard] at (1.700,-2.380) {};  %
    \node[cell, fill=latHard] at (2.380,-2.380) {};  %
    \node[cell, fill=latHard] at (3.360,-0.340) {};  %
    \node[cell, fill=latHard] at (4.040,-0.340) {};  %
    \node[cell, fill=latHard] at (4.720,-0.340) {};  %
    \node[res, fill=latXP] at (5.400,-0.340) {};  %
    \node[cell, fill=latHard] at (3.360,-1.020) {};  %
    \node[res, fill=latHard] at (4.040,-1.020) {};  %
    \node[res, fill=latHard] at (4.720,-1.020) {};  %
    \node[cell, fill=latXP] at (5.400,-1.020) {};  %
    \node[cell, fill=latHard] at (3.360,-1.700) {};  %
    \node[res, fill=latHard] at (4.040,-1.700) {};  %
    \node[res, fill=latHard] at (4.720,-1.700) {};  %
    \node[cell, fill=latXP] at (5.400,-1.700) {};  %
    \node[res, fill=latXP] at (3.360,-2.380) {};  %
    \node[cell, fill=latXP] at (4.040,-2.380) {};  %
    \node[cell, fill=latXP] at (4.720,-2.380) {};  %
    \node[cell, fill=latXP] at (5.400,-2.380) {};  %
    \node[cell, fill=latHard] at (0.340,-3.360) {};  %
    \node[cell, fill=latHard] at (1.020,-3.360) {};  %
    \node[cell, fill=latHard] at (1.700,-3.360) {};  %
    \node[cell, fill=latHard] at (2.380,-3.360) {};  %
    \node[cell, fill=latHard] at (0.340,-4.040) {};  %
    \node[cell, fill=latHard] at (1.020,-4.040) {};  %
    \node[cell, fill=latHard] at (1.700,-4.040) {};  %
    \node[cell, fill=latHard] at (2.380,-4.040) {};  %
    \node[cell, fill=latHard] at (0.340,-4.720) {};  %
    \node[cell, fill=latHard] at (1.020,-4.720) {};  %
    \node[cell, fill=latHard] at (1.700,-4.720) {};  %
    \node[cell, fill=latHard] at (2.380,-4.720) {};  %
    \node[cell, fill=latHard] at (0.340,-5.400) {};  %
    \node[cell, fill=latHard] at (1.020,-5.400) {};  %
    \node[cell, fill=latHard] at (1.700,-5.400) {};  %
    \node[res, fill=latHard] at (2.380,-5.400) {};  %
    \node[res, fill=latXPtwo] at (3.360,-3.360) {};  %
    \node[cell, fill=latXPtwo] at (4.040,-3.360) {};  %
    \node[cell, fill=latXPtwo] at (4.720,-3.360) {};  %
    \node[cell, fill=latXP] at (5.400,-3.360) {};  %
    \node[cell, fill=latXPtwo] at (3.360,-4.040) {};  %
    \node[res, fill=latXPtwo] at (4.040,-4.040) {};  %
    \node[res, fill=latXPtwo] at (4.720,-4.040) {};  %
    \node[cell, fill=latXP] at (5.400,-4.040) {};  %
    \node[cell, fill=latXPtwo] at (3.360,-4.720) {};  %
    \node[res, fill=latXPtwo] at (4.040,-4.720) {};  %
    \node[res, fill=latXPtwo] at (4.720,-4.720) {};  %
    \node[cell, fill=latXP] at (5.400,-4.720) {};  %
    \node[cell, fill=latXP] at (3.360,-5.400) {};  %
    \node[cell, fill=latXP] at (4.040,-5.400) {};  %
    \node[cell, fill=latXP] at (4.720,-5.400) {};  %
    \node[res, fill=latXP] at (5.400,-5.400) {};  %
    \node[ref] at (5.400,-0.340) {T\ref{thm:xp}};
    \node[ref] at (4.040,-1.020) {T\ref{thm:wtwo-from-hitting-set}};
    \node[ref] at (4.720,-1.020) {T\ref{thm:wtwo-add-from-hitting-set}};
    \node[ref] at (4.040,-1.700) {T\ref{thm:pnph-pre-const}};
    \node[ref] at (4.720,-1.700) {T\ref{cor:ell-init-pre-del}};
    \node[ref] at (3.360,-2.380) {T\ref{thm:xp}};
    \node[ref] at (2.380,-5.400) {T\ref{thm:big-coW-hardness}};
    \node[ref] at (3.360,-3.360) {T\ref{thm:xp}};
    \node[ref] at (4.040,-4.040) {T\ref{thm:wtwo-from-hitting-set}};
    \node[ref] at (4.720,-4.040) {T\ref{thm:wtwo-add-from-hitting-set}};
    \node[ref] at (4.040,-4.720) {T\ref{thm:pnph-pre-const}};
    \node[ref] at (4.720,-4.720) {T\ref{cor:ell-init-pre-del}};
    \node[ref] at (5.400,-5.400) {T\ref{thm:big-coW-hardness}};
    \node[res, fill=latFPT, minimum width=0.6cm, minimum height=5.660cm] at (6.380,-2.870) {};  %
    \node[ref] at (6.380,-2.870) {T\ref{thm:width:FPT:atoms}};
    \node[head, anchor=base] at (6.380,0.16) {$\PARatoms$};
    \node[res, fill=latFPT, minimum width=0.6cm, minimum height=5.660cm] at (7.060,-2.870) {};  %
    \node[ref] at (7.060,-2.870) {T\ref{thm:width:FPT:actions}};
    \node[head, anchor=base] at (7.060,0.16) {$|\STRActions|$};
    \node[head, anchor=base] at (6.720,0.62) {with};
    \draw[line width=0.4pt] (6.080,0.53) -- (7.360,0.53);
    \draw[hardarrow] (2.570,-5.320) -- (2.570,-0.440);
    \draw[hardarrow] (2.300,-5.250) -- (0.440,-5.250);
    \draw[hardarrow] (1.890,-5.320) -- (1.890,-0.440);
    \draw[hardarrow] (1.210,-5.320) -- (1.210,-0.440);
    \draw[hardarrow] (0.530,-5.320) -- (0.530,-0.440);
    \draw[hardarrow] (4.230,-0.940) -- (4.230,-0.440);
    \draw[hardarrow] (4.910,-0.940) -- (4.910,-0.440);
    \draw[hardarrow] (3.960,-0.870) -- (3.460,-0.870);
    \draw[hardarrow] (3.960,-1.550) -- (3.460,-1.550);
    \draw[hardarrow] (3.960,-0.190) -- (3.460,-0.190);
    \draw[xparrow] (5.210,-0.420) -- (5.210,-2.280);
    \draw[xparrow] (3.440,-2.530) -- (4.620,-2.530);
    \draw[hardarrow] (5.590,-5.320) -- (5.590,-0.440);
    \draw[hardarrow] (5.320,-5.250) -- (3.460,-5.250);
    \draw[hardarrow] (5.320,-2.230) -- (3.460,-2.230);
    \draw[hardarrow] (4.230,-3.960) -- (4.230,-3.460);
    \draw[hardarrow] (4.910,-3.960) -- (4.910,-3.460);
    \draw[hardarrow] (3.960,-3.890) -- (3.460,-3.890);
    \draw[hardarrow] (3.960,-4.570) -- (3.460,-4.570);
    \draw[hardarrow] (3.960,-3.210) -- (3.460,-3.210);
    \draw[xparrow] (3.170,-3.440) -- (3.170,-5.300);
    \draw[xparrow] (3.440,-3.510) -- (5.300,-3.510);
    \draw[xparrow] (3.440,-4.190) -- (5.300,-4.190);
    \draw[xparrow] (3.440,-4.870) -- (5.300,-4.870);
    \draw[xparrow] (3.440,-5.550) -- (5.300,-5.550);
    \node[head, anchor=base] at (0.340,0.16) {--};
    \node[head, anchor=base] at (1.020,0.16) {$\mathsf{a}$};
    \node[head, anchor=base] at (1.700,0.16) {$\mathcal{I}$};
    \node[head, anchor=base] at (2.380,0.16) {$\mathcal{I}\mkern1mu\mathsf{a}$};
    \node[head, anchor=base] at (1.360,0.62) {without~$\length$};
    \draw[line width=0.4pt] (0.040,0.53) -- (2.680,0.53);
    \node[head, anchor=base] at (3.360,0.16) {--};
    \node[head, anchor=base] at (4.040,0.16) {$\mathsf{a}$};
    \node[head, anchor=base] at (4.720,0.16) {$\mathcal{I}$};
    \node[head, anchor=base] at (5.400,0.16) {$\mathcal{I}\mkern1mu\mathsf{a}$};
    \node[head, anchor=base] at (4.380,0.62) {with~$\length$};
    \draw[line width=0.4pt] (3.060,0.53) -- (5.700,0.53);
    \node[head, anchor=east] at (-0.12,-0.340) {--};
    \node[head, anchor=east] at (-0.12,-1.020) {$\mathcal{G}$};
    \node[head, anchor=east] at (-0.12,-1.700) {$\mathsf{p}$};
    \node[head, anchor=east] at (-0.12,-2.380) {$\mathcal{G}\mkern1mu\mathsf{p}$};
    \node[head, rotate=90, anchor=base] at (-0.72,-1.360) {without~$\width$};
    \draw[line width=0.4pt] (-0.63,-0.040) -- (-0.63,-2.680);
    \node[head, anchor=east] at (-0.12,-3.360) {--};
    \node[head, anchor=east] at (-0.12,-4.040) {$\mathcal{G}$};
    \node[head, anchor=east] at (-0.12,-4.720) {$\mathsf{p}$};
    \node[head, anchor=east] at (-0.12,-5.400) {$\mathcal{G}\mkern1mu\mathsf{p}$};
    \node[head, rotate=90, anchor=base] at (-0.72,-4.380) {with~$\width$};
    \draw[line width=0.4pt] (-0.63,-3.060) -- (-0.63,-5.700);
  \end{tikzpicture}
  \caption{The parameterized complexity of \WIDTH{} for every combination of
    $\width$, $\length$, $\PARinit$, $\PARgoal$, $\PARpre$, $\PARadd$,
    $\PARatoms$, and~$|\STRActions|$. The color of a cell gives the complexity
    for the corresponding combination: \gridkey{latFPT}~\FPT{};
    \gridkey{latXPtwo}~in \XP{} and \Wtwoh; \gridkey{latXP}~in \XP{} and
    \coWoneh; \gridkey{latHard}~\NPh or \coNPh already for constant values of
    the parameters. Every combination that contains $\PARatoms$ or
    $|\STRActions|$ is \FPT{}, whatever else it contains, as shown on the right.
    For every other combination, the block says whether it contains~$\width$
    and~$\length$, the row which of $\PARgoal$ (written~$\mathcal{G}$) and
    $\PARpre$ (written~$\mathsf{p}$) it contains, and the column which of
    $\PARinit$ (written~$\mathcal{I}$) and $\PARadd$ (written~$\mathsf{a}$).
    A cell with a thick border is proved directly in the theorem it refers to. An arrow passes the complexity of the
    cell where it starts on to every cell that it crosses or points into: red
    arrows pass hardness to subsets, and green arrows pass membership in \XP{}
    to supersets. Adding~$\PARdel$ never changes the membership in the classes
    \FPT{} and \XP{}, nor the studied \coNPhness{} and \NPhness{} results, so we
    exclude it from the picture.}
  \label{fig:results}
\end{figure}

Taken together, our results confirm the conclusion
of~\citet{son-umb-hel-lip-sar:c:computing-planning-width} in a strong form.
Computing width remains hard even under restrictions that hold in the
subproblems solved by width-based planners, namely a single goal atom, as in
serialized search, and a constant number of preconditions and effects per
action. 

\smallskip
\noindent\emph{For readability, the proofs of the results marked with~$\appsymb$ are deferred to the supplementary material.}

\paragraph{Further Related Work.}
The parameterized analysis of planning dates back to \citet{dow-fel-ste:c:parameterized-complexity-a-framework-for-systematically-confronting-computational-intractability}, who showed that plan existence is \Woneh with respect to the plan length. It is, in fact, \Wtwoc~\cite{bac-che-jon-ord-sze:c:the-complexity-of-planning-revisited} and thus in \XP, whereas computing width is \NPh already for optimal plans of length~$2$. Apart from syntactic restrictions~\cite{byl:j:the-computational-complexity-of-propositional-strips-planning}, islands of tractability for planning arise from restrictions on the causal graph~\cite{bra-dom:j:structure-and-complexity-in-planning-with-unary-operators,gim-jon:j:the-complexity-of-planning-problems-with-simple-causal-graphs,kat-dom:j:new-islands-of-tractability-of-cost-optimal-planning,che-gim:j:causal-graphs-and-structurally-restricted-planning}. Other notions of width in planning differ from the one studied here. In factored planning, the interaction of variables is measured by a width in the sense of \citet{fre:j:a-sufficient-condition-for-backtrack-free-search}, typically via tree decompositions~\cite{ami-eng:c:factored-planning,bra-dom:c:factored-planning-how-when-and-when-not}, and \citet{che-gim:c:act-local-think-global-width-notions-for-tractable-planning} introduced a notion of width under which planning is polynomial for every fixed width. Finally, width measures that are themselves hard to compute are familiar from graph and hypergraph theory. Computing treewidth is \NPh~\cite{arn-cor-pro:j:complexity-of-finding-embeddings-in-a-k-tree} but \FPT with respect to the width~\cite{bod:j:a-linear-time-algorithm-for-finding-tree-decompositions-of-small-treewidth}, and hypertree width can be recognized in polynomial time for every fixed width~\cite{got-leo-sca:j:hypertree-decompositions-and-tractable-queries} but is \Wtwoh with respect to the width~\cite{got-gre-leo-sca:c:hypertree-decompositions-questions-and-answers}. Planning width is harder still, as already deciding whether it is at most~$1$ is \coNPc~\cite{son-umb-hel-lip-sar:c:computing-planning-width}.

\section{Preliminaries}
We denote by~\No{} the set of nonnegative integers, and let~$\N \coloneqq \No
\setminus \{0\}$. For some~$t \in \N$, we refer to the set~$\{1, 2, \ldots, t\}$
as~$[t]$, and we define~$[t]_0 \coloneqq [t] \cup \{0\}$.

\subsection{Planning and Width}

\newcommand{\STRAdd}{\ensuremath{\operatorname{add}}}
\newcommand{\STRDel}{\ensuremath{\operatorname{del}}}
\newcommand{\STRPre}{\ensuremath{\operatorname{pre}}}

A planning instance~$(\STRAtoms, \STRInit, \STRActions, \STRGoal)$ in the STRIPS
model~\cite{fik-nil:j:strips-a-new-approach-to-the-application-of-theorem-proving-to-problem-solving} succinctly represents a state system over the~\emph{states}~$s \subseteq
\STRAtoms$, represented by the subsets of the set~$\STRAtoms$ of \emph{atoms},
with the sets~$\STRInit \subseteq \STRAtoms$ and~$\STRGoal \subseteq \STRAtoms$
corresponding to, respectively, the
\emph{initial state} and the \emph{goal state} and the set~$\STRActions$ of
\emph{actions} describing transitions between states. Each action~$a \in
\STRActions$ is a triple~$(\STRPre(a), \STRAdd(a), \STRDel(a))$, where
$\STRPre(a) \subseteq \STRAtoms$, $\STRAdd(a) \subseteq \STRAtoms$, $\STRDel(a)
\subseteq \STRAtoms$ represent, in order, the~\emph{preconditions}, the
\emph{add effects}, and the~\emph{delete effects} of action~$a$. An instance is
\emph{delete-free} if~$\STRDel(a) = \emptyset$ for every action~$a \in \STRActions$.

An action~$a \in \STRActions$ is \emph{valid} for some state~$s \subseteq
\STRAtoms$ if $\STRPre(a) \subseteq s$. If an action~$a$ is valid for some
state~$s$, then \emph{applying $a$ to $s$} results in a new state~$s' = f(s, a)
\coloneqq (s \setminus \STRDel(a)) \cup \STRAdd(a)$. An action sequence~$(a_1,
a_2, \ldots, a_\ell) \in \STRActions^{\ell}$, $\ell \in \No$, is an~\emph{action
plan of length~$\ell$ for} state $t \subseteq \STRAtoms$, or
alternatively~\emph{reaches} state~$t$, if there is an induced sequence~$(s_0,
s_1, \ldots, s_\ell)$ of states such that $s_0 = \STRInit{}$, $t
\subseteq s_\ell$, and, for each $i \in [\ell]$, $s_i = f(s_{i-1}, a_i)$. An
action plan~$p$ for~$t \subseteq \STRAtoms$ is \emph{optimal} if there is no
shorter action plan~$p'$ for~$t$.

Let us fix some sequence~$\lambda = (s_0, s_1, \ldots, s_\ell)$ of states.
We say that~$\lambda$ is~\emph{admissible} if~$s_0 \subseteq \STRInit$ and, for
each~$i \in [\ell]$, for \emph{every} optimal plan~$p$ for~$s_{i-1}$ there is a
valid action~$a \in \STRActions$ such that extending~$p$ with~$a$ yields an
optimal plan for~$s_i$. Further, an admissible sequence $\lambda$ is \emph{goal-admissible}
if all optimal plans for~$s_\ell$ are also optimal for~$\STRGoal$.
We define the \emph{width}~$\width(\lambda)$ of $\lambda$ as the size of the
maximum state in~$\lambda$; formally~$\width(\lambda) \coloneqq \max_{i \in
[\ell]_0} |s_i|$.

Let~$\Lambda$ be the collection of all goal-admissible sequences for some planning
instance~$\STRInstance$. Then, with a slight abuse of notation and
following~\citet{son-umb-hel-lip-sar:c:computing-planning-width},
the~\emph{width}~$\width(\STRInstance)$ of~$\STRInstance$ is~$\infty$ if there
is no action plan for~$\STRGoal$, it is~$0$ if~$\STRGoal \subseteq \STRInit$,
and it is the minimum width over all sequences in~$\Lambda$ otherwise.

\begin{example}
    To illustrate the definition, consider a delete-free instance with atoms $\STRAtoms = \{r, p, q, g\}$, the initial state $\STRInit = \{r\}$, the goal $\STRGoal = \{g\}$, and four actions: $a_p$ and~$a_q$ require~$r$ and add~$p$ and~$q$, respectively, $a_{pq}$ requires~$r$ and adds both~$p$ and~$q$, and $a_g$ requires~$p$ and~$q$ and adds~$g$. The only optimal plan for~$\STRGoal$ is $(a_{pq}, a_g)$. The sequence $(\{r\},\{p\},\{g\})$ is not admissible: $(a_p)$ is an optimal plan for~$\{p\}$, but no single action extends it to a plan for~$\{g\}$. By symmetry, the same holds for~$\{q\}$ in place of~$\{p\}$. In contrast, $(a_{pq})$ is the only optimal plan for~$\{p,q\}$, and extending it with~$a_g$ yields an optimal plan for~$\{g\}$. Hence, the sequence $(\{r\},\{p,q\},\{g\})$ is goal-admissible, and the width of the instance is~$2$.
\end{example}

A low width of a planning instance suggests that the existing algorithms
for finding an action plan for the goal state run quickly. Consequently,
computing the instance's width could help in approximating how long it would
take to solve the instance. We formulate finding an instance's width as a
computational decision problem as follows.  

\defProblemQuestion{\WIDTH}%
{A planning instance~$\STRInstance = (\STRAtoms, \STRInit, \STRActions,
\STRGoal)$ and the width upper-bound~$\width \in \No$.}
{Is~$\STRInstance$ of width at most~$\width$?}

We now list the parameters that we use to dissect the computational complexity of~\WIDTH{}. The length~$\length$ of an optimal
plan for~$\STRGoal$ and the width~$\width$ itself are perhaps the most natural parameters
intuitively describing the difficulty of a process modeled by an input instance.
Indeed, at first glance one could expect that for very small values of any of
these parameters, solving an input instance could be just a short pen-and-paper
exercise. Further, a number of parameters can be used to restrict the dynamics
of the modeled state system. Specifically, we use~$\PARpre$, $\PARadd$,
$\PARdel$ to denote, respectively, the maximum number of preconditions,
add effects, and delete effects of an action in the instance under consideration. More
structural restrictions correspond to the overall numbers~\PARatoms{} of atoms
and~$|\STRActions|$ of actions, and the sizes~\PARinit{} and~\PARgoal{} of the
initial and goal states. In
addition to the parameterization by single parameters listed above, we
subsequently study parameterizations by all combinations of them. For example, a
parameter~$(\PARadd + \length)$ intuitively means that we consider instances whose
optimal plan is short and the number of atoms added by any action is small.

\subsection{Parameterized Complexity and Its Toolbox}
\label{sec:parameterized-complexity}

To analyze \WIDTH{} in a fine-grained way, we use the framework of parameterized complexity. Consider some computational decision problem~$P$. The corresponding
\emph{parameterized problem}~$P'$ consists of instances being
tuples~$(\mathcal{I}, x)$, where~$\mathcal{I}$ is an instance of~$P$ and~$x$ is
a~\emph{parameter}, typically representing numerically a certain property
of~$\mathcal{I}$ or the sought solution. Formally, we say that $P'$ is
\emph{fixed-parameter tractable}, $P' \in \FPT$ in short, if there exists an
algorithm, called an~\emph{\FPT-algorithm}, that solves every instance~$(\mathcal{I}, x)$ of~$P'$ in
time~$\Oh{f(x) \cdot |\mathcal{I}|^{c}}$, where~$|\mathcal{I}|$ is the length of
the encoding of~$\mathcal{I}$, $f$ is some computable function of solely
parameter~$x$, and~$c$ is some constant. Indeed, the requested running time
guarantees that any potential exponential blow-up in the computation time is
solely related to the value of parameter~$x$ and that the latter \emph{does not}
influence the polynomial-time part~$|\mathcal{I}|^{c}$ of the bound. The
intuition here is thus that one can efficiently decide~$P'$ for small values
of parameter~$x$. If there is an algorithm for deciding~$P'$ guaranteeing a
significantly less restrictive running-time~$\Oh{|\mathcal{I}|^{f(x)}}$, we say
that~$P' \in \XP$. While the containment in~$\XP$ still gives a desirable
polynomial-time computability for a fixed value of~$x$, growing~$x$ influences
\emph{the exponent} of the running time causing the latter to grow
asymptotically much quicker than that of \FPT{}-algorithms. Moreover, the
parameterized complexity theory defines a hierarchy of middle-ground complexity
classes~$\Wt$, $t \in \N$; their exact definitions are not necessary to
understand our paper so we skip them. It is known that $\FPT \subseteq \Wone
\subseteq \Wtwo \subseteq \cdots \subseteq \XP$, and, crucially, it is widely
believed that the containment is strict\footnote{This hypothesis is similar to
that of~$\clsP \neq \NP$.}.

To classify the problems with respect to their (parameterized) computational
hardness, we use~$\Wthness$. It is defined analogously to the hardness in the
classical complexity theory but over the notion of~\emph{parameterized
reductions} instead of standard polynomial-time many-one reductions. For this
paper, it is enough to say a parameterized reduction from some problem
parameterized by~$k$ to another one parameterized by~$k'$ is a polynomial-time
many-one reduction between these problems, additionally guaranteeing that the
value of the new parameter~$k'$ depends solely on~$k$. 

The two paragraphs above yield two important techniques that we extensively use
in our paper. First, precluding fixed-parameter tractability of a parameterized
problem goes by providing a parameterized reduction from another $\Wh$ or
$\coWh$~problem.
Second, reducing from an $\NPh$ or $\coNPh$ problem to a parameterized problem
with a fixed value of the parameter shows that the latter problem is further not
even in \XP{}, unless $\clsP = \NP$. We refer the reader to
textbooks~\citep{nie:b:invitation-to-fixed-parameter-algorithms,dow-fel:b:fundamentals-of-parameterized-complexity,cyg-fom-kow-lok-mar-pil-pil-sau:b:parameterized-algorithms}
for a detailed treatment of the topic.

\section{Intractability Results}
\label{sec:hardness}

In this section, we show that \WIDTH remains intractable under most combinations of the restrictions introduced above. We proceed in two steps. First, we show that the problem is \NPh already for instances whose optimal plan consists of two actions, and that this holds under several different additional restrictions on the initial state, the goal, and the actions. Notably, in such instances, planning is easy: an optimal plan can be found by simply trying all pairs of actions. Hence, unless $\clsP = \NP$, deciding the width of such an instance is harder than solving it. Second, since all these results rely on instances of large width, we turn to the smallest possible width and show that deciding whether the width is at most $1$ is \coNPh even if the initial state, the goal, and all actions' preconditions and effects are of constant size.

Before we turn to the hardness results, we observe that in the two regimes studied in this section, the problem actually belongs to \NP{} and \coNP{}, respectively. Hence, the complexity lower bounds presented here are essentially tight.

\begin{lemma}[\appref{lem:membership}]\label{lem:membership}
  \WIDTH is in \NP{} when restricted to instances whose optimal plan length is bounded by a constant, and in \coNP{} when restricted to instances in which the width upper-bound~$\width$ is bounded by a constant.
\end{lemma}
\appendixproof{lem:membership}{
\begin{proof}
  Observe first that if $(s_0,\ldots,s_t)$ is a goal-admissible sequence, then, by induction, the optimal plans for~$s_i$ have length exactly~$i$, and the optimal plans for~$s_t$ are optimal for~$\STRGoal$. Hence, $t$ equals the optimal plan length~$\length$, and all states of the sequence are pairwise different.

  For the first claim, let~$c$ be a constant with $\length \leq c$. A
  goal-admissible sequence~$\lambda$ of width at most~$\width$ has at most~$c+1$
  states and serves as a certificate. To verify it, we enumerate all action
  sequences of length at most~$c$, of which there are at most
  $(|\STRActions|+1)^c$, determine the optimal plans for~$\STRGoal$ as well as
  for every state of~$\lambda$, and check the conditions of the definition
  directly.

  For the second claim, let~$k$ be a constant with $\width \leq k$. We give a
  nondeterministic polynomial-time algorithm that accepts if and only if the
  width is larger than~$\width$. If $\STRGoal \subseteq \STRInit$, it rejects.
  Otherwise, let~$\mathcal{X}$ be the family of all sets of at most~$\width$
  atoms and let $B = |\mathcal{X}| \leq (\PARatoms+1)^k$. Let~$R_0$ consist of
  all $X \in \mathcal{X}$ with $X \subseteq \STRInit$, and, for $i \geq 1$, let~$R_i$ consist of all $Y \in \mathcal{X}$ for which there is $X \in R_{i-1}$ such that every optimal plan for~$X$ can be extended by a valid action to an optimal plan for~$Y$. By definition, the width is at most~$\width$ if and only if, for some~$i$, there is $X \in R_i$ all of whose optimal plans are optimal for~$\STRGoal$. By the observation above, the optimal plans for the sets in~$R_i$ have length exactly~$i$, and $R_i = \emptyset$ for $i \geq B$.

  The algorithm computes sets $L_0, \ldots, L_{B-1}$ as follows. It sets $L_0 = R_0$. For $i \geq 1$ and every pair $X \in L_{i-1}$, $Y \in \mathcal{X}$, it guesses an action sequence~$p$ of length at most~$i$ and \emph{refutes} the pair if $p$ is an action plan for~$Y$ of length at most~$i-1$, or if $p$ is an action plan for~$X$ of length exactly~$i-1$ that no single action extends to an action plan for~$Y$. Then, $L_i$ consists of all~$Y$ contained in some pair that was not refuted. Finally, for every~$i$ and every $X \in L_i$, the algorithm guesses an action sequence~$p$ of length at most~$i$ and \emph{discards}~$X$ if $p$ is an action plan for~$\STRGoal$ of length less than~$i$, or if $p$ is an action plan for~$X$ of length exactly~$i$ that is not an action plan for~$\STRGoal$. It accepts if and only if every set of every~$L_i$ was discarded. Since~$k$ is a constant, the algorithm makes polynomially many guesses of polynomial length.

  We claim that $R_i \subseteq L_i$ for all guesses. Indeed, let $Y \in R_i$ be witnessed by $X \in R_{i-1} \subseteq L_{i-1}$. Then, $Y$ has no action plan of length at most~$i-1$, and every action plan for~$X$ of length~$i-1$ is optimal and can be extended to an action plan for~$Y$; so the pair is never refuted. Consequently, if the width is at most~$\width$, then some~$L_i$ contains a set~$X$ whose optimal plans have length~$i$ and are all optimal for~$\STRGoal$. Such a set is never discarded, and the algorithm rejects.

  Conversely, assume that the width is larger than~$\width$. We show that there are guesses with $L_i = R_i$ for all~$i$. Let $X \in R_{i-1}$ and let $Y \in \mathcal{X}$ be such that some optimal plan for~$X$ cannot be extended to an optimal plan for~$Y$. If~$Y$ has an action plan of length at most~$i-1$, we guess it. Otherwise, every one-action extension of an optimal plan for~$X$ that is a plan for~$Y$ is optimal for~$Y$, so some optimal plan for~$X$ has no such extension, and we guess this plan. In both cases the pair is refuted. Finally, no $X \in R_i$ has the property that all its optimal plans are optimal for~$\STRGoal$. Hence, some optimal plan for~$X$ is not an action plan for~$\STRGoal$, or there is an action plan for~$\STRGoal$ of length less than~$i$; guessing it discards~$X$, and the algorithm accepts.
\end{proof}
}

\subsection{Short Optimal Plans}\label{sec:opt-plans}

All results of this subsection are obtained by reductions from the following classic problem.

\defProblemQuestion{\hittingSetProb}%
    {A~\emph{universe}~$\universe = \{u_1, u_2, \ldots, u_{|\universe|}\}$, a family~$\subsetsFam = \{\sset_1, \sset_2, \ldots, \sset_{|\subsetsFam|}\}$ of subsets of~$\universe$, and a positive integer~$k$.}%
    {Is there a subset~$\hSet \subseteq \universe$, called a~\emph{hitting set}, of size at most~$k$ such that $\hSet \cap \sset_i \neq \emptyset$ for each~$i \in [|\subsetsFam|]$?}

\hittingSetProb{} is \NPh and \Wtwoh{} with respect to the solution size~$k$~\cite{dow-fel:j:fixed-parameter-tractability-and-completeness-basic-results}. Its restriction to instances in which every set of~$\subsetsFam$ has size two is known as~\vertexCover{}; it remains \NPh, but it is in \FPT{} with respect to~$k$~\cite{bus-gol:j:nondeterminism-within-p}.

All our reductions share one idea. The optimal plan of the constructed instance has length two, so every goal-admissible sequence consists of three states: a subset of the initial state, a middle state, and a final state. The instance is designed so that the middle state has to contain a hitting set, as otherwise some optimal plan for it cannot be extended towards the goal. The individual reductions differ in how the elements and the sets are encoded and, consequently, in which parameters stay constant. We start with delete-free instances with a single initial atom and a single goal atom.

\begin{theorem}\label{thm:wtwo-add-from-hitting-set}
  \WIDTH{} is \NPc, and \Wtwoh{} when parameterized by the width~$\width$, even for delete-free instances with a single initial atom, a single goal atom, and an optimal plan of length two.
\end{theorem}
\begin{proof}
  \newcommand{\ATinit}{\ensuremath{\mathit{start}}}
  \newcommand{\ATgoal}{\ensuremath{\mathit{goal}}}
  \newcommand{\ACcompl}{\ensuremath{\mathord{\rightarrow\mkern-3.5mu\mid\mkern-2.5mu}}}
  \newcommand{\ACdumstep}{\ensuremath{\rightarrow}}
  \newcommand{\ACpick}{\ensuremath{\mathit{pick}}}

  \newcommand{\repres}{\ensuremath{R}}
  \newcommand{\optplan}{\ensuremath{p^*}}

  We give a parameterized polynomial-time reduction from \hittingSetProb{}. Let
  us thus fix its instance~$\instance$ with a universe~\universe{}, a
  family~$\subsetsFam = (\sset_1, \sset_2, \ldots, \sset_{|\subsetsFam|})$ of
  its subsets, and a size~$k \in [|\subsetsFam|]$ of the sought hitting set. We
  also define a set of the~\emph{representatives}~$\repres$ constructed by taking
  an arbitrary element from each set~$\sset \in \subsetsFam$.

  Reinterpreting the elements of the universe as atoms, we build a planning
  instance~$\STRInstance$ with the set~$\STRAtoms = \universe \cup \{\ATinit,
  \ATgoal\}$, the initial state~$\STRInit = \{\ATinit\}$, and the goal
  state~$\STRGoal = \{\ATgoal\}$. Let us now list the actions of~$\STRInstance$,
  each of which is delete-free:
  \begin{cblock}
    \begin{tabular}{r|lll}
      & pre & add
      \\ \midrule
      $\ACdumstep$ & $\ATinit$ & \universe\\ 
      $\ACpick_i$ & \ATinit{} & $\universe \setminus \sset_i$\\
      $\ACcompl$ & \repres & \ATgoal 
    \end{tabular}
  \end{cblock}
  Finally, we let $\STRInstance$ ask for a width~$\width$ of at most~$k$.

  Let us first make some introductory observations for~$\STRInstance$. It is easy
  to check that the action plan~$\optplan \coloneqq (\ACdumstep, \ACcompl)$, of
  length~$2$, is the only optimal plan for~$\STRGoal$; in particular,
  $\ACcompl$ is not valid after any action~$\ACpick_i$, as~$\repres
  \not\subseteq \universe \setminus \sset_i$. Hence, each goal-admissible
  sequence is of the form~$(s_0, x, y)$, where~$\optplan$ is the only optimal
  plan for~$y$. Since every optimal plan for~$x$ is extended by a single action
  to~$\optplan$, the plan~$(\ACdumstep)$ is the only optimal plan for~$x$; in
  particular, $x \not\subseteq \STRInit$ and~$x \subseteq \universe \cup
  \{\ATinit\}$.

  We are now ready to argue that if~$\instance$ has a hitting set~$\hSet$ of
  size at most~$k$, then~$\STRInstance$ has a goal-admissible sequence of width at
  most~$k$. Consider the admissible sequence~$(\{\ATinit\}, \hSet, \{\ATgoal\})$
  of width at most~$k$. Referring hereafter to~\hSet{} also as a state, we note
  that there is an optimal plan~$(\ACdumstep)$ for~$\hSet$. In fact, we claim
  that this is the only optimal plan for~$\hSet$. Indeed, for the initial
  state~$\STRInit = \{\ATinit\}$, the only valid actions except for~\ACdumstep{}
  are actions~$\ACpick_i$, $i \in [|\subsetsFam|]$. So let us consider applying
  some action~$\ACpick_i$, $i \in [|\subsetsFam|]$, with the corresponding
  set~$S_i \in \subsetsFam$ and add effects~$\STRAdd(\ACpick_i) \coloneqq \universe
  \setminus \sset_i.$ Because~$\hSet$ is a hitting set, so~$\hSet \cap \sset_i
  \neq \emptyset$, there is a universe element~$u \in \universe$ such that~$u
  \in \hSet$ and~$u \in \sset_i$. Consequently, we have that $u \notin \universe
  \setminus \sset_i = \STRAdd(\ACpick_i)$. This means that the
  plan~$(\ACpick_i)$ is not a plan for~$\hSet$ because applying~$\ACpick_i$
  gives the state~$\{\ATinit\} \cup \STRAdd(\ACpick_i)$ which does not
  contain~$u$; or, in other words, $\hSet \not\subseteq \{\ATinit\} \cup
  \STRAdd(\ACpick_i)$. Hence, we know that~$\lambda \coloneqq (\ACdumstep)$ is
  the only optimal plan for~$\hSet$. Since~$\lambda$ can be extended
  with~$\ACcompl$ to obtain~\optplan{}, which is optimal for~$\{\ATgoal\}$ as
  shown above, sequence~$(\{\ATinit\}, \hSet, \{\ATgoal\})$ is goal-admissible.
  This proves the target claim that if~$\instance$ has a hitting set~$\hSet$ of
  size at most~$k$, then~$\STRInstance$ has a goal-admissible sequence of width at
  most~$k$.

  Let us now show that if~$\instance$ has no hitting set of size at
  most~$k$, then the width of~$\STRInstance$ is greater than~$k$. Assume, for
  contradiction, that there is a goal-admissible sequence~$(s_0, x, y)$
  with~$|x| \leq k$, and let~$Y \coloneqq x \setminus \{\ATinit\}$, which is a
  subset of~$\universe$ by the observations above.
  Since~$\instance$ has no hitting set of size at most~$k$, we know there must
  be some set~$\sset_i \in \subsetsFam$ such that~$Y \cap \sset_i = \emptyset$.
  Equivalently, it holds that~$Y \subseteq \universe \setminus \sset_i =
  \STRAdd(\ACpick_i)$. Consider a plan~$\lambda = (\ACpick_i)$. Since $Y
  \subseteq \STRAdd(\ACpick_i)$, clearly $\lambda$ is an optimal plan for~$x$.
  However, $\lambda$ differs from~$(\ACdumstep)$, which is, by the observations
  above, the only optimal plan for~$x$; a contradiction. Therefore, the width
  of~$\STRInstance$ is larger than~$k$, which we needed to show. This concludes
  the correctness.

  The above reduction naturally runs in polynomial time. Reusing~$k$ as the
  parameter of instance~$\instance$, the constructed instance~$\STRInstance$
  admits the parameter values $\PARdel = 0$, $\PARinit = \PARgoal = 1$, $\length
  = 2$, and~$\width = k$. These observations, altogether, show the
  target~$\NPhness$ and~\Wtwohness{}, which completes the proof.
  The membership in \NP{} follows from \Cref{lem:membership}.
\end{proof}

In the reduction above, the actions add many atoms at once. This is, however,
avoidable, if the atoms representing the universe are true initially and the
actions delete them instead of adding them. Then, adding one atom per action
suffices. The price is a large initial state and delete effects, whose size
equals the size of the sets to be hit. Consequently, \NPhness{} holds
already for two delete effects per action, via \vertexCover{}, whereas the
\Wtwohness{} requires sets, and hence delete effects, of unbounded size.

\begin{theorem}[\appref{thm:wtwo-from-hitting-set}]\label{thm:wtwo-from-hitting-set}
    \WIDTH{} is \Wtwoh{} when parameterized by the width~$\width$, even for instances with a single goal atom, an optimal plan of length two, and actions with a single add effect. It is \NPc even if, additionally, every action has at most two delete effects.
\end{theorem}
\appendixproof{thm:wtwo-from-hitting-set}{
\begin{proof}
  \newcommand{\ATinit}{\ensuremath{\mathit{start}}}
  \newcommand{\ATgoal}{\ensuremath{\mathit{goal}}}
  \newcommand{\ATspec}{\ensuremath{\mathit{spec}}}
  \newcommand{\ACcompl}{\ensuremath{\mathord{\rightarrow\mkern-3.5mu\mid\mkern-2.5mu}}}
  \newcommand{\ACdumstep}{\ensuremath{\rightarrow}}
  \newcommand{\ACpick}{\ensuremath{\mathit{pick}}}

  \newcommand{\repres}{\ensuremath{R}}
  \newcommand{\optplan}{\ensuremath{p^*}}

  We give a parameterized polynomial-time reduction from \hittingSetProb{}. Let
  us thus fix its instance~$\instance$ with a universe~\universe{}, a
  family~$\subsetsFam = (\sset_1, \sset_2, \ldots, \sset_{|\subsetsFam|})$ of
  its subsets, and a size~$k \in [|\subsetsFam|]$ of the sought hitting set. We
  also define a set of the~\emph{representatives}~$\repres$ constructed by taking
  an arbitrary element from each set~$\sset \in \subsetsFam$.

  We follow a similar pattern to that of~\Cref{thm:wtwo-add-from-hitting-set}
  and thus construct instance~$\STRInstance$ with the set~$\STRAtoms = \universe
  \cup \{\ATinit, \ATgoal, \ATspec\}$ of atoms and the goal state~$\STRGoal =
  \{\ATgoal\}$. In contrast to that proof, we this time let the initial
  state~$\STRInit = \{\ATinit\} \cup \universe$. We enumerate the actions
  of~$\STRInstance$ below.
  \begin{cblock}
    \begin{tabular}{r|lll}
      & pre & del & add
      \\ \midrule
      $\ACdumstep$ & $\ATinit$ & & $\ATspec$ \\ 
      $\ACpick_i$ & \ATinit & $\sset_i$ & $\ATspec$\\
      $\ACcompl$ & \repres{}, $\ATspec$ & & \ATgoal 
    \end{tabular}
  \end{cblock}
  We set the upper-bound~$\width$ for the constructed instance~$\STRInstance$
  to~$k+1$ and this concludes the construction of~$\STRInstance$.

  Before we proceed with proving the correctness of the reduction, consider an
  action plan~$\optplan \coloneqq (\ACdumstep, \ACcompl)$. One can easily verify
  that~$\optplan$ is an optimal plan for~$\STRGoal$, and thus the length of an
  optimal plan for~$\STRInstance$ is~two.

  We now show that $\instance$ has a hitting set of size at most~$k$ if and only
  if the width of $\STRInstance$ is at most~$\width \coloneqq k+1$, starting from the forward
  direction. To this end assume that~$\hSet$ is a hitting set such that $|\hSet|
  \leq k$. We construct the sequence~$\lambda \coloneqq (\{\ATinit\}, \hSet \cup
  \{\ATspec\}, \{\ATgoal\})$ of states. Let us now discuss all optimal action
  plans for~$\hSet \cup \{\ATspec\}$. Clearly, one of them is the
  plan~$(\ACdumstep)$. Other candidates are plans~$(\ACpick_i)$, $i \in
  [|\subsetsFam|]$, so let us fix some~$i \in [|\subsetsFam|]$ for the ongoing
  argument. We know that since~$\hSet$ is a hitting set, then~$\hSet \cap
  \sset_i \neq \emptyset$.  This, in turn, means that action~$\ACpick_i$ deletes
  at least one atom in~$\hSet$ when applied. Therefore, $\hSet \not\subseteq
  f(\STRInit, \ACpick_i)$, so the plan $(\ACpick_i)$ does not reach~$\hSet$. The
  argument is valid without loss of generality for each value of~$i$, which
  implies that the plan~$(\ACdumstep)$ is the only optimal plan for~$\hSet \cup
  \{\ATspec\}$. As extending~$(\ACdumstep)$ with action~$\ACcompl$ gives~$\optplan$, the
  sequence~$\lambda$ is a goal-admissible sequence of width~$k+1$, which
  concludes the proof for the forward direction.

  Instead of directly showing the opposite direction, we rather show the inverse
  of the forward direction, that is, if~$\instance$ does not have a hitting set
  of size at most~$k$, then the width of~$\STRInstance$ is greater than~$k+1$. Note
  first that, by definition, each goal-admissible sequence in~$\STRInstance$
  starts with a subset of~$\STRInit$. Thus, to minimize the width of an
  admissible sequence, we can assume that each goal-admissible sequence starts
  precisely with~$\{\ATinit\}$. Since the optimal plan for~$\STRInstance$ has
  length~$2$, the length of a goal-admissible sequence is precisely~$3$.
  Further, since by construction atom~$\ATgoal$ cannot be added by a single
  action applied to state~$\{\ATinit\}$, then~$\ATgoal$ has to be at earliest
  in the third, that is last, state of every goal-admissible sequence
  for~$\STRInstance$. Moreover, note that by construction every optimal plan
  for~$\{\ATgoal\}$ must use~$\ACcompl$, which is the only action adding
  atom~$\ATgoal$. In fact, the last state has to contain~$\ATgoal$, as every
  state without~$\ATgoal$ is reached already by the single
  action~$\ACdumstep$. So, at this point we know that each such sequence is of
  the form~$(\{\ATinit\}, x, y)$, where~$\ATgoal \in y$ and~$x \subseteq
  \STRAtoms \setminus \{\ATgoal\}$.
  Yet, if~$x$ does not contain~$\ATspec$, then~$x$ would be a subset
  of~$\STRInit$, making the optimal plan for~$x$ of length~$0$, which
  would contradict that~$x$ can be the second state of any admissible sequence.
  Thus, finally, $\ATspec \in x$, and we let~$Y \coloneqq x \cap \universe$.
  
  We now show that~$Y$ is of size at least~$k+1$, which implies that the width
  of~$\STRInstance$ is larger than~$k+1$. Assume otherwise. Since~$\instance$
  has no hitting set of size at most~$k$, there is some set~$\sset_i \in
  \subsetsFam$ for which~$Y \cap \sset_i = \emptyset$. Then, the action
  plan~$(\ACpick_i)$ is optimal for~$x$. Indeed, $f(\STRInit, \ACpick_i)$
  contains~$\ATinit$ and~$\ATspec$, the latter added
  by~$\ACpick_i$, and it contains~$Y$ because, as $Y \cap \sset_i = \emptyset$, $Y
  \subseteq \universe \setminus \sset_i = \universe \setminus \STRDel(\ACpick_i)
  \subseteq f(\STRInit, \ACpick_i)$. However, the plan~$(\ACpick_i)$ cannot
  be extended by a single action to a plan for~$y$, because~$\ATgoal \in y$ and
  action~$\ACcompl$ is not
  valid for~$f(\STRInit, \ACpick_i)$. Indeed, because $f(\STRInit,
  \ACpick_i)$ does not contain~$\sset_i$, which was deleted by $\ACpick_i$, as a
  subset, it in particular does not contain the representative of~$\sset_i$
  from~$\repres$. This contradicts the admissibility of the sequence.
  Therefore, $|Y| \geq k+1$ and~$|x| \geq k+2$, and hence the width
  of~$\STRInstance$ is at least~$k+2$, which completes the proof of correctness.

  Clearly, the presented reduction runs in polynomial time. The
  constructed instance~$\STRInstance$ admits the parameter values $\PARgoal =
  \PARadd = 1$, $\length = 2$, and~$\width = k+1$, where~$k$ is the parameter
  of~$\instance$. Overall, these observations give the claimed~\Wtwohness{}.
  Further, consider restricting~\hittingSetProb{} in the reduction to its
  specialization~\vertexCover{}, in which every set~$\sset_i$ is of size~$2$.
  Then, the constructed~$\STRInstance$ has delete effects of constant size~$2$, which
  bounds parameter $\PARdel$ by a constant~$2$ and yields the target~\NPhness{}
  and completes the proof.

  Finally, the membership in \NP{} follows from \Cref{lem:membership}.
\end{proof}
}

In both reductions above, the final action admits many preconditions; namely, it
requires one representative of every set. We can, however, move this requirement
from the preconditions
to the goal. Applied to the previous reduction, this yields hardness for actions
with a single precondition and a single add effect, at the cost of a large goal.

\begin{theorem}[\appref{thm:pnph-pre-const}]\label{thm:pnph-pre-const}
    \WIDTH{} is \Wtwoh{} when parameterized by the width~$\width$, even for instances with an optimal plan of length two and actions with a single precondition and a single add effect. It is \NPc even if, additionally, every action has at most two delete effects.
\end{theorem}
\appendixproof{thm:pnph-pre-const}
{
\begin{proof}
  \newcommand{\ATinit}{\ensuremath{\mathit{start}}}
  \newcommand{\ATgoal}{\ensuremath{\mathit{goal}}}
  \newcommand{\ATspec}{\ensuremath{\mathit{spec}}}
  \newcommand{\ACcompl}{\ensuremath{\mathord{\rightarrow\mkern-3.5mu\mid\mkern-2.5mu}}}
  \newcommand{\ACdumstep}{\ensuremath{\rightarrow}}
  \newcommand{\ACpick}{\ensuremath{\mathit{pick}}}

  \newcommand{\repres}{\ensuremath{R}}
  \newcommand{\optplan}{\ensuremath{p^*}}

  We give a polynomial-time reduction from~\hittingSetProb{} that is similar to the
  one from~\Cref{thm:wtwo-from-hitting-set}. Instead of repeating the whole
  construction and the whole argument therein, we describe a few necessary
  changes that one needs to perform to get the proof.  

  So, let us consider the constructed instance~$\STRInstance$ of~$\WIDTH$ from the
  proof of~\Cref{thm:wtwo-from-hitting-set}. We make the following changes, thus
  obtaining~$\STRInstance'$. Retaining the notation from the previous proof, we
  first let the goal state in~$\STRInstance'$ be~$\STRGoal = \{\ATgoal\} \cup R$.
  Second, we change the definition of action~$\ACcompl$ by removing set~\repres{}
  from the action's preconditions. For readability, below we present the whole
  set of actions of~$\STRInstance'$ after the described change: 
  \begin{cblock}
    \begin{tabular}{r|lll}
      & pre & del & add
      \\ \midrule
      $\ACdumstep$ & $\ATinit$ & & $\ATspec$ \\ 
      $\ACpick_i$ & \ATinit & $\sset_i$ & $\ATspec$\\
      $\ACcompl$ & $\ATspec$ & & \ATgoal 
    \end{tabular}
  \end{cblock}

  To show the correctness of the reduction, the argument
  from~\Cref{thm:wtwo-from-hitting-set} needs just two adjustments. First,
  having a hitting set~$\hSet$ of the original instance, we construct a
  goal-admissible sequence~$(\{\ATinit\}, \hSet \cup \{\ATspec\}, \hSet \cup
  \{\ATgoal\})$ of width~$k+1$. The second adjustment alters the form of admissible
  sequences available in the second part of the proof. Namely, instead
  of~$(\{\ATinit\}, Y \cup \{\ATspec\} ,\{\ATgoal\})$, we now require the
  form~$(\{\ATinit\}, Y \cup \{\ATspec\} , Y \cup \{\ATgoal\})$, where~$Y
  \subseteq \STRAtoms \setminus \{\ATinit, \ATgoal, \ATspec\} = \universe$. The
  change follows from the fact that the single atom~$\{\ATgoal\}$ is achievable
  by plans of the form~$(\ACpick_i, \ACcompl)$, $i \in [|\subsetsFam|]$, which
  are optimal for~$\{\ATgoal\}$ but do not reach~$\STRGoal$, because~$\ACpick_i$
  deletes the representative of~$\sset_i$ from~$\repres \subseteq \STRGoal$.
  This contradicts the requirement of goal-admissibility that all optimal plans
  for the last state are also optimal for~$\STRGoal$. With these changes, the
  argument follows similarly.

  As the new instance~$\STRInstance'$ admits the parameters $\PARadd = \PARpre =
  1$, $\length = 2$, and $\width = k + 1$, where~$k$ is the parameter
  of~\hittingSetProb{} the claimed~\Wtwohness{} follows. Using~\vertexCover{},
  which results in the delete effects of actions~$\ACpick$ being of size two, instead of
  the general~\hittingSetProb{} yields the~\NPhness{}, which concludes the
  proof.

  Finally, the membership in \NP{} follows from \Cref{lem:membership}.
\end{proof}
}

Applying the same trick to the delete-free reduction
from~\Cref{thm:wtwo-add-from-hitting-set} gives the last result of this
subsection. The problem stays hard for delete-free instances with a single
initial atom in which every action has a single precondition.

\begin{theorem}[\appref{cor:ell-init-pre-del}]\label{cor:ell-init-pre-del}
    \WIDTH{} is \NPc, and \Wtwoh{} when parameterized by the width~$\width$, even for delete-free instances with a single initial atom, an optimal plan of length two, and actions with a single precondition.
\end{theorem}
\appendixproof{cor:ell-init-pre-del}
{
\begin{proof}
  \newcommand{\ATinit}{\ensuremath{\mathit{start}}}
  \newcommand{\ATgoal}{\ensuremath{\mathit{goal}}}
  \newcommand{\ATspec}{\ensuremath{\mathit{spec}}}
  \newcommand{\ACcompl}{\ensuremath{\mathord{\rightarrow\mkern-3.5mu\mid\mkern-2.5mu}}}
  \newcommand{\ACdumstep}{\ensuremath{\rightarrow}}
  \newcommand{\ACpick}{\ensuremath{\mathit{pick}}}

  \newcommand{\repres}{\ensuremath{R}}
  \newcommand{\optplan}{\ensuremath{p^*}}

  We adapt the reduction from~\Cref{thm:wtwo-add-from-hitting-set} in a similar
  way as we adapted the reduction from~\Cref{thm:wtwo-from-hitting-set} in the
  proof of~\Cref{thm:pnph-pre-const}. 

  Consider the instance~$\STRInstance$ from the reduction
  in~\Cref{thm:wtwo-add-from-hitting-set}. We change~$\STRInstance$ as follows,
  arriving at instance~$\STRInstance'$ of~$\WIDTH$. First, we add a new
  atom~$\ATspec$. Second, reusing the set of the representatives~$\repres$, we
  update the goal state such that in~$\STRInstance'$ it is~$\repres \cup
  \{\ATgoal\}$. Third, we slightly alter the actions of~$\STRInstance$ changing
  the preconditions of~$\ACcompl$ from~$\repres$ to~$\{\ATspec\}$. This change
  requires adapting the add effects of the other actions too, so we present the
  whole set of actions of~$\STRInstance'$:
  \begin{cblock}
    \begin{tabular}{r|lll}
      & pre & add
      \\ \midrule
      $\ACdumstep$ & $\ATinit$ & \universe, \ATspec\\ 
      $\ACpick_i$ & \ATinit{} & $\universe \setminus \sset_i$, \ATspec\\
      $\ACcompl$ & \ATspec  & \ATgoal
    \end{tabular}
  \end{cblock}
  Finally, in contrast to the proof
  of~\Cref{thm:wtwo-add-from-hitting-set}, we set the width upper-bound
  of~$\STRInstance'$ to~$\width \coloneqq k+1$.

  The correctness of the reduction follows by arguments similar to those in the
  two previous proofs; namely of~\Cref{thm:wtwo-add-from-hitting-set}
  and~\Cref{thm:pnph-pre-const}. As before, the plan~$\optplan \coloneqq
  (\ACdumstep, \ACcompl)$ is the only optimal plan for~$\STRGoal$. In
  particular, every plan~$(\ACpick_i, \ACcompl)$, $i \in [|\subsetsFam|]$,
  reaches~$\ATgoal$ but not the representative of~$\sset_i$ from~$\repres
  \subseteq \STRGoal$. Hence, every goal-admissible sequence consists of three
  states~$(s_0, x, y)$, where the only optimal plan for~$x$ is~$(\ACdumstep)$
  and the only optimal plan for~$y$ is~$\optplan$.

  Assume first that~$\instance$ has a hitting set~$\hSet$ of size at most~$k$.
  We claim that the sequence~$(\{\ATinit\}, \hSet, \hSet \cup \{\ATgoal\})$,
  whose width is at most~$k+1$, is goal-admissible. Indeed, exactly as in the
  proof of~\Cref{thm:wtwo-add-from-hitting-set}, no plan~$(\ACpick_i)$
  reaches~$\hSet$, so~$(\ACdumstep)$ is the only optimal plan for~$\hSet$. For
  the same reason, no plan~$(\ACpick_i, \ACcompl)$ reaches~$\hSet \cup
  \{\ATgoal\}$, so~$\optplan$, which extends~$(\ACdumstep)$ by a single action,
  is the only optimal plan for~$\hSet \cup \{\ATgoal\}$.

  In the opposite direction, let~$(s_0, x, y)$ be a goal-admissible sequence.
  The state~$y$ contains~$\ATgoal$, as every set of the remaining atoms is
  reached already by the plan~$(\ACdumstep)$ of length one. Moreover, $y$
  contains an atom of every set~$\sset_i$, $i \in [|\subsetsFam|]$, as
  otherwise~$(\ACpick_i, \ACcompl)$ would be an optimal plan for~$y$ different
  from~$\optplan$. Hence, $y \setminus \{\ATgoal\}$ contains a hitting set, and
  if~$\instance$ has no hitting set of size at most~$k$, then~$|y| \geq k+2$
  and the width of~$\STRInstance'$ is larger than~$k+1$.

  Naturally, instance~$\STRInstance'$ clearly admits the values $\PARdel = 0$,
  $\PARinit = \PARpre = 1$, $\length = 2$, and~$\width = k+1$ of the parameters,
  where~$k$ is the parameter of~\hittingSetProb{}, which gives the
  claimed~\NPhness{} and~\Wtwohness{}.

  Finally, the membership in \NP{} follows from \Cref{lem:membership}.
\end{proof}
}

\subsection{Small Width}

In all four reductions from~\Cref{sec:opt-plans} above, the width of the
constructed instance grows with the size of the sought hitting set. It calls for
asking whether the problem becomes easier for instances of small width.
\citet{son-umb-hel-lip-sar:c:computing-planning-width} showed that it remains
\coNPh for every fixed width~$\width \geq 1$. We strengthen this result in two
ways. First, we show that deciding whether the width is at most one is \coNPh
even for delete-free instances with a single initial atom, a single goal atom,
and actions with at most three preconditions and two add effects. Second, the
only parameter that is not constant in our reduction is the optimal plan length, 
and it depends solely on the parameter of the problem we reduce from. Hence, the
problem is \coWoneh{} even with respect to the combination of all the mentioned
parameters. This time, we reduce from the
\Woneh \multicoloredIndependentSet{}
problem~\cite{pie:j:on-the-parameterized-complexity-of-the-fixed-alphabet-shortest-common-supersequence-and-longest-common-subsequence-problems,fel-her-ros-via:j:on-the-parameterized-complexity-of-multiple-interval-graph-problems},
whose rich structure is especially useful in this kind of proof.

\begin{theorem}[\appref{thm:big-coW-hardness}]\label{thm:big-coW-hardness}
    Deciding whether a planning instance has width at most one is \coNPc, even for delete-free instances with a single initial atom, a single goal atom, and actions with at most three preconditions and two add effects. For such instances, the problem is moreover \coWoneh{} when parameterized by the optimal plan length~$\length$.
\end{theorem}
\begin{proofsketch}
  \newcommand{\ATend}{\ensuremath{\mathit{end}}}
  \multicoloredIndependentSet{} takes as input a vertex-colored graph with
  $h$~colors and asks for a collection of $h$ pairwise non-adjacent vertices of
  different colors; the problem is \Woneh{} when parameterized by~$h$. The
  instance~$\STRInstance$ of~$\WIDTH$ constructed in the reduction from
  instance~$\instance$ of the original problem encodes the selection of the
  $h$~vertices and then of~$\nicefrac{h(h-1)}{2}$~``non-edges'' using actions,
  one per selection. Thanks to that, if~$\instance$ admits a solution, the
  structure of~$\STRInstance$ ensures that there is an optimal action
  plan~$\lambda$ of length~$\ell-1 \approx h^2$ for some distinguished
  state~$x = \{\ATend\}$. By construction, $\STRInstance$ also always admits another
  optimal plan~$\lambda'$ for~$x$. State~$x$ furthermore has to be reached
  by~\emph{every} plan for~\STRGoal{}, and (as a consequence of the former) its
  atom has to be contained in the second-to-last state of every
  goal-admissible sequence for~$\STRInstance$.

  The catch is twofold. First, while~$\lambda'$ can be extended with a single
  action to reach~$\STRGoal$, $\lambda$ cannot. Second, if~$\lambda$ is not an
  optimal plan for~$x$, then $\lambda'$ is the only optimal plan for~$x$, which
  yields a goal-admissible sequence~$S$ of width~$1$ containing~$x$ as one of
  the states.
  Consequently, if~$\instance$ does not have a solution, $\width(\STRInstance) =
  1$ due to~$S$. On the other hand, if~$\instance$ has a solution, then the
  state~$x$ in the sequence~$S$ can be reached optimally by~$\lambda$. Yet,
  because~$\lambda$ cannot be extended to reach~$\STRGoal$, this invalidates
  that~$S$ is goal-admissible. Our construction guarantees that to prevent this,
  the state~$x$ within~$S$ has to be enlarged by at least one atom, thus
  implying~$\width(\STRInstance) \geq 2$, which establishes the reduction.
\end{proofsketch}
\appendixproof{thm:big-coW-hardness}{
\begin{proof}
  \newcommand{\ATv}{\ensuremath{\mathit{vert}}}
  \newcommand{\ATchose}{\ensuremath{\mathit{chose}}}
  \newcommand{\ATdum}{\ensuremath{\mathit{dum}}}
  \newcommand{\ATgoal}{\ensuremath{\mathit{goal}}}
  \newcommand{\ATend}{\ensuremath{\mathit{end}}}
  \newcommand{\ATinit}{\ensuremath{\mathit{start}}}
  \newcommand{\ACcompl}{\ensuremath{\mathord{\rightarrow\mkern-3.5mu\mid\mkern-2.5mu}}}
  \newcommand{\ACpicke}{\ensuremath{\mathit{epick}}}
  \newcommand{\ACpickv}{\ensuremath{\mathit{vpick}}}
  \newcommand{\ACfinPick}{\ensuremath{\mathit{finpick}}}
  \newcommand{\ACseldum}{\ensuremath{\bot}}
  \newcommand{\ACselind}{\ensuremath{\top}}
  \newcommand{\ACdumstep}{\ensuremath{\mathit{\rightarrow}}}

  \newcommand{\optplan}{\ensuremath{p^*}}
    We give a parameterized polynomial-time reduction from \multicoloredIndependentSet{}, which is \NPh and \Woneh with respect to the number~$h$ of colors~\cite{pie:j:on-the-parameterized-complexity-of-the-fixed-alphabet-shortest-common-supersequence-and-longest-common-subsequence-problems} and defined as follows.
    \begin{center}
        \defProblemQuestion{\multicoloredIndependentSet}%
            {A vertex-colored graph~$G=(V,E)$ with $h$~colors.}%
            {Is there a \emph{colorful independent set} of size~$h$, that is, a collection of $h$ pairwise non-adjacent vertices of disjoint colors?} 
    \end{center}

    Towards this end, let us fix an
  instance~$\instance$ of \multicoloredIndependentSet{} consisting of a graph
  $G=(V,E)$ and the number~$h$ of colors. Without loss of generality, we assume
  that all vertices of the same color form a clique and that each
  color consists of the same number~$q$ of vertices.

  Before we proceed, let us introduce some necessary notation. For each color~$j
  \in [h]$, we denote by~$V^j = \{v^j_1, v^j_2, \ldots, v^j_{q}\}$ the vertices
  colored~$j$. Further, let $\overline{E^x_y}$ be the set of \emph{non-edges}
  of~$G$ between vertices of colors~$x$ and $y$, that is, $\overline{E^x_y}
  \coloneqq \{\{u,v\} \mid u \in V^x \land v \in V^y \land \{u,v\} \notin E\}$. We label the
  elements of every set~$\overline{E^x_y}$ arbitrarily, and refer to them
  by~$\overline{E^x_y}(i)$, where~$i \in [|\overline{E^x_y}|]$. Additionally, we
  define~$r \coloneqq h + \nicefrac{h(h-1)}{2}$. Eventually, we order
  arbitrarily all pairs~$(x,y)\in [h] \times [h]$, $x<y$, and denote by~$g(x,y)
  \in [r-h]$ the position of~$(x,y)$ in this order.

  We now transform~$\instance$ into an instance~$\STRInstance$ of~\WIDTH{} as follows.
  First, we reinterpret the vertices in~$V$ as atoms~$V$. Then, for each~$j \in
  [r]_0$, we add two atoms~$\ATchose_j$ and~$\ATdum_j$. Finally, we add three
  auxiliary atoms~$\ATinit$, $\ATend$, and $\ATgoal$. Then, we let the
  initial state be~$\STRInit = \{\ATinit\}$ and the goal state be~$\STRGoal =
  \{\ATgoal\}$. Next, we define the following actions, each without
  delete effects, which we discuss in more detail later:
  \begin{cblock}
    \begin{tabular}{r|ll}
      action & pre & add
      \\ \midrule
      $\ACselind$ & \ATinit & $\ATchose_0$ \\
      $\ACseldum$ & \ATinit & $\ATdum_0$ \\
      $\ACdumstep_i$ & $\ATdum_{i-1}$ & $\ATdum_{i}$ \\
      $\ACdumstep_{r+1}$ & $\ATdum_{r}$ & $\ATend$ \\
      $\ACpickv(j,i)$ & $\ATchose_{j-1}$ 
      & $v^j_i$, $\ATchose_j$ \\
      $ \ACpicke(x,y,i)$ &
      $ \ATchose_{h + g(x,y)-1},  \overline{E^x_y}(i)$ 
      & $\ATchose_{h + g(x,y)}$ \\
      $\ACfinPick$ & $\ATchose_r$ &  
      $\ATend$ \\
      $\ACcompl$ & $\ATend$, $\ATdum_{0}$ &  
      $\ATgoal$ \\
    \end{tabular}
  \end{cblock}
  \noindent{}
  We finalize building~$\STRInstance$ by setting the width-upper
  bound~$\width = 1$.

  First, note that~$\STRInstance$ admits the optimal action plan~$\optplan \coloneqq
  (\ACseldum, \ACdumstep_1, \ACdumstep_2, \ldots, \ACdumstep_{r+1}, \ACcompl)$
  of length~$r+3$. Indeed, applying action~$\ACcompl$ is necessary to
  reach~\STRGoal{}, which implies that the first action of each optimal plan
  for~$\STRInstance$ is~$\ACseldum$. From here, it is easy to verify that the only
  way to reach~$\STRGoal$ is to apply the chain of all actions~\ACdumstep{} in
  the natural order.

  Further, observe that the atom~$\ATend$ is necessary to reach~$\STRGoal$.
  There are two ways to reach a state containing~$\ATend$, which are either
  through applying~$\ACdumstep_{r+1}$ or~\ACfinPick. By construction,
  following the first~$r+1$ actions of~$\optplan$ is the only way to
  make~$\ACdumstep_{r+1}$ valid. On the other hand, $\ACfinPick$ requires the
  atom~$\ATchose_r$, which can only be added by some action~$a$ from the family
  of~$\ACpicke$ actions whose precondition is~$\ATchose_{r-1}$. Yet, $a$ needs
  atom~$\ATchose_{r-2}$, which in turn can only be added by an action requiring
  atom~$\ATchose_{r-3}$. Repeating this chain of implications until~$\ATchose_0$
  is reached leads to an observation that making~\ACfinPick{} valid requires at
  least~$r+1$ actions, with the first one being~$\ACselind$.

  Let us now show that if~$\instance$ admits a multicolored independent set~$H$,
  then an optimal action plan making~$\ACfinPick{}$ valid, i.e., an action plan
  for state~$\{\ATchose_{r}\}$, is of length~$(r+1)$. To see this, without loss
  of generality, let $H$ consist of vertices~$\{v^1_{1}, v^2_{1}, \ldots,
  v^h_{1}\}$; indeed, we can always relabel vertices to meet this simplifying
  assumption. Because~$H$ is an independent set, for each pair~$(x, y)$ of
  colors, such that~$x < y$, it holds that $\{v^x_1,v^y_1\} \in
  \overline{E^x_y}$; again, without loss of generality assume that for each
  such~$x$ and~$y$, $\{v^x_1,v^y_1\} = \overline{E^x_y}(1)$. Let us now build
  the action plan~$p$ as follows.  First, apply action~$\ACselind$ and then all
  actions~$\ACpickv(j,1)$, $j \in [h]$, in the order of increasing~$j$. Finally,
  apply actions~$\ACpicke(x,y,1)$, where~$(x,y) \in [h] \times [h]$, one by one
  in the order of increasing values of~$g(x,y) \in [r-h]$. Naturally,
  plan~$p$ is of length~$1 + h + r-h = r + 1$. Further, after
  adding atom~$\ATchose_0$ as the effect of the first applied
  action~$\ACselind$, plan~$p$ applies those $h$ actions of type~$\ACpickv$
  whose overall effect is to add atoms of all vertices in~$H$ and
  atoms~$\ATchose_1$ to~$\ATchose_h$.  Then, because for each pair~$(x,y)$,
  $x<y$, we have that $\{v^x_1,v^y_1\} \in \overline{E^x_y}$, every
  action~$\ACpicke(x,y,1)$ has its precondition $\overline{E^x_y}$ met.
  Since~$p$ applies actions~$\ACpicke(x,y,1)$ following the ordering induced
  by~$g(x,y)$, the last action of~$p$ (which is the action~$\ACpicke(x,y,1)$ for
  which~$g(x,y) = r-h$) adds atom~$\ATchose_{r}$, thus making~$\ACfinPick{}$
  valid. Recall that by construction to make~$\ACfinPick$ valid one needs to add
  all atoms~$\ATchose_r$ preceded with applying~$\ACselind$. Since every action
  adds at most one atom of type~$\ATchose$, the first~$i+1$ actions of $p$ are
  in fact optimal for every state~$\{\ATchose_i\}$ for $i \in [r]_0$. 

  We now show that there is a goal-admissible sequence of width~$\width$
  for~$\STRInstance$ if and
  only if~$\instance$ has no multicolored independent set, which yields the
  claimed $\coNPhness$.

  Let us first assume that there is no multicolored independent set
  in~$\instance$. We argue
  that in this case the sequence~$\lambda = (\ATinit, \ATdum_0, \ATdum_1,
  \ldots, \ATdum_r, \ATend, \ATgoal)$ is goal-admissible, thus showing that the
  width of~$\STRInstance$ is at most~$\width$. Clearly $\ATinit \subseteq
  \STRInit$ and by construction there is exactly one optimal plan for
  each~$\ATdum_i$, $i \in [r]_0$; the plan consists of the first $i+1$~actions
  of~$p^*$. Further, consider state~$\{\ATend\}$. Since~$\instance$ has no
  multicolored independent set, for every possible action plan~$(\ACselind,
  \ACpickv(1, i_1), \ACpickv(2, i_2), \ldots, \ACpickv(h, i_h))$, the plan
  cannot be extended with a sequence of $r-h$ \ACpicke{} actions to
  make~$\ACfinPick$ valid. Consequently, there is no action plan of
  length~$r+2$ for~$\{\ATend\}$ using action~$\ACfinPick$. Indeed, such a plan
  has to add each of the atoms~$\ATchose_0, \ATchose_1, \ldots, \ATchose_r$ by a
  separate action, so, apart from~$\ACfinPick$, it consists of~$\ACselind$,
  exactly one action~$\ACpickv$ for each color, and exactly one
  action~$\ACpicke$ for each pair of colors, which we have just excluded. Note
  that longer plans of this kind may exist, as nothing prevents a plan from
  applying several actions~$\ACpickv$ for the same color. This in turn means that the only
  optimal action plan for~$\{\ATend\}$ consists of the first~$r+2$~actions
  of~$p^*$. Recall that applying the last action~$p^*$ reaches~$\STRGoal$, which
  is equal to~$\{\ATgoal\}$ being the last state of~$\lambda$. Since we have
  already established above that for each two states~$s$ and~$s'$ of $\lambda$,
  such that $s$ directly precedes~$s'$ in~$\lambda$, and for every optimal
  plan~$P$ for~$s$, there is some action that allows to extend~$P$ to an optimal
  plan for~$s'$, sequence~$\lambda$ is goal-admissible. The width of~$\lambda$
  is clearly~$\width=1$, so~$\STRInstance$ is of width at most~$\width$
  if~$\instance$ has no multicolored independent set.

  For the opposite direction, assume that~$\instance$ admits a multicolored
  independent set. First, observe that the sequence~$\lambda = (\ATinit,
  \ATdum_0, \ATdum_1, \ldots, \ATdum_r, \{\ATend, \ATdum_0\}, \ATgoal)$ is
  goal-admissible. Since each optimal action plan for state~$\{\ATend, \ATdum_0\}$
  must apply~$\ACseldum$, we get that the first $(r+2)$~steps of~$p^*$ form the
  only such an optimal plan. Hence, applying the reasoning from the paragraph
  above for all other states of~$\lambda$, we get that~$\lambda$ is
  goal-admissible and thus the width of~$\STRInstance$ is at most~$2$. We now argue,
  that there is no goal-admissible sequence of width~$1$
  for~$\STRInstance$ (in this case of~$\instance$ having a multicolored
  independent set). Assume for contradiction that there is such a
  goal-admissible sequence~$\lambda^*$. Note that each state in~$\lambda^*$ consists
  of a single atom. Let us consider some state~$s = \{x\}$, $x \in
  \STRAtoms \setminus \{\ATend, \ATgoal\}$. By construction, there either is an
  optimal plan for~$s$ of length at most~$r+1$ or there is no plan for~$s$ at
  all. Additionally, by construction and by the existence of~$p^*$, each
  optimal action plan for state~$\{\ATend\}$ is of length~$r+2$ and for
  state~$\{\ATgoal\}$ of length~$r+3$. Consequently, since~$\lambda^*$ is
  goal-admissible, its last state is~$\{\ATgoal\}$. Indeed, all optimal plans for
  the last state are also optimal for~$\STRGoal$ and thus have length~$r+3$,
  whereas the optimal plans for every other single atom are shorter. Further,
  by admissibility, every optimal plan for the second-to-last state~$s'$
  of~$\lambda^*$ can be extended by a single action to an optimal plan
  for~$\{\ATgoal\}$, so the optimal plans for~$s'$ have length~$r+2$. Since the
  optimal plan length for~$s$ is at most~$r+1$, letting~$s'$ be~$s$ would
  yield a contradiction. Hence, $s'$ has to be~$\{\ATend\}$. However,
  because~$\instance$ has a multicolored independent set, we can construct an
  action plan for~$\{\ATend\}$ using the observation that there is an action
  plan~$P$ for state~$\{\ATchose_r\}$ of length~$r+1$, established earlier.
  Indeed, extending~$P$ with action~$\ACfinPick$, we get a plan~$P'$ of length~$r+2$
  for $\{\ATend\}$, and this plan is optimal. However, there is no action with
  which we can extend~$P'$ to reach the goal state because~$P'$ does not
  use~$\ACseldum$ so atom~$\ATdum_0$ is not added. This means that
  for~$\lambda^*$ and its state~$\{\ATend\}$, there is an optimal plan
  reaching~$\{\ATend\}$ which cannot be extended to an optimal plan for the next
  state in~$\lambda^*$. This contradicts the admissibility of~$\lambda^*$, and
  in turn the existence of~$\lambda^*$. It consequently shows that
  if~$\instance$ admits a multicolored independent set, then there is a
  goal-admissible sequence of width~$2$ but not one of width~$1$, so the width
  of~$\STRInstance$ is~$2$. Hence~$\STRInstance$ is a no-instance, which proves the
  correctness of the reduction. 

  Since the presented reduction clearly runs in polynomial time and the values
  of parameters of~$\STRInstance$ are $\PARdel = 0$, $\PARinit = \PARgoal = \width
  = 1$, $\PARadd = 2$, and~$\PARpre = 3$, we obtain the claimed~$\coNPhness$.
  The~\coWonehness{} follows additionally from the fact that the length~$\length$
  of an optimal plan for~$\STRInstance$ is a function of solely~$h$; namely~$\ell
  = r +3 = h + \nicefrac{h(h-1)}{2} + 3$, which completes the proof.
  Finally, the membership in \coNP{} follows from \Cref{lem:membership}.
\end{proof}
}

\Cref{thm:big-coW-hardness} excludes, unless $\FPT = \Wone$, an FPT algorithm
for every combination of the width, the optimal plan length, the sizes of the
initial state and the goal, and the numbers of preconditions, add effects, and
delete effects. Note, however, that the optimal plan length $\length$ of the
instances constructed in its proof is not bounded by a constant. This is not a
coincidence, as in \Cref{thm:xp} we show that \WIDTH can be solved in polynomial
time whenever both $\width$ and $\length$ are constant.

\section{Islands of Tractability}

The previous section paints a rather negative picture: \WIDTH remains hard even
if the optimal plan has length two, and even if the width is one and the initial
state, the goal, and the preconditions and effects of all actions are of
constant size. In this section, we turn to the positive side and identify two
main sources of tractability.
First, the problem becomes fixed-parameter tractable once the overall size of
the instance is restricted, that is, when the number of atoms or the number of
actions is small. Second, it becomes polynomial-time solvable when both the
width and the optimal plan length are bounded by a constant, either directly or
through other parameters. Together with the complexity lower bounds
in~\Cref{sec:hardness}, this completes the complexity landscape of \WIDTH, as
presented in \Cref{fig:results}.

We start with the number of atoms. If an instance has only a few atoms, then it
also has only a few states, and we can generate its whole state space. The
remaining difficulty is that width is not defined by a single plan but by all
optimal plans across all sets of atoms. We show that everything the definition
asks for can nevertheless be read off the state space.

\begin{theorem}[\appref{thm:width:FPT:atoms}]\label{thm:width:FPT:atoms}
 \WIDTH can be decided in $2^{\Oh{\PARatoms}}\cdot|\STRActions|$ time. In
 particular, it is fixed-parameter tractable when parameterized by the number of
 atoms~$\PARatoms$.
\end{theorem}
\appendixproof{thm:width:FPT:atoms}{
\begin{proof}
    \newcommand{\dist}{\operatorname{dist}}
    \newcommand{\cost}{\operatorname{cost}}
    \newcommand{\Opt}{\operatorname{Opt}}
    Let $\STRInstance = (\STRAtoms,\STRInit,\STRActions,\STRGoal)$ be a planning instance, let $\width\in\No$ be the width bound, and let $n = \PARatoms$. The algorithm first uses breadth-first search to explicitly construct the whole state space of $\STRInstance$, which consists of at most $2^n$ states. Then, based on the state space, it creates an auxiliary \emph{tuple graph}~\cite{lip-gef:c:width-and-serialization-of-classical-planning-problems}, in which all goal-admissible sequences of width at most $\width$ form paths.
    
    First, we generate the state space, which is a digraph $D_\STRInstance$ over
    the set of states. In particular, we run a breadth-first search from the
    initial state $\STRInit$, generating for each visited state $s$ and every
    action $a\in\STRActions$ valid for $s$ its successor $f(s,a)$. Moreover,
    during the search, we compute for every visited state $s$ its distance
    $\dist(s)$ from the initial state, which is the length of a shortest action
    plan whose induced sequence of states ends with $s$. Once the search
    concludes, we end up with a digraph containing exactly the \emph{reachable}
    states, that is, the states induced by some action plan.

    Next, recall that the definition of goal-admissible sequences concerns only optimal plans for sets of atoms, and everything we need to know about such plans can be read off the constructed state space. Indeed, an action plan for a set $X \subseteq \STRAtoms$ is simply an action plan ending in some reachable state containing $X$. In particular, if no reachable state contains $X$, then there is no action plan for $X$. Otherwise, the length of an optimal plan for $X$, denoted by $\cost(X)$, is the smallest distance $\dist(s)$ over all reachable states $s\supseteq X$, and the optimal plans for $X$ are exactly the shortest action plans ending in one of the states of
    \[
        \Opt(X) = \{ s \mid s \in V(D_\STRInstance) \land X \subseteq s \land \dist(s) = \cost(X) \}\,.
    \]

    Now, we are ready to construct the tuple graph $T$. It contains a vertex for every $X \subseteq \STRAtoms$ of size at most $\width$ for which an action plan exists. Moreover, there is an arc from $X$ to $Y$ whenever $\cost(Y) = \cost(X) + 1$ and for every $s\in\Opt(X)$ there is an action $a\in\STRActions$ valid for $s$ such that $Y \subseteq f(s,a)$. Observe that this is the case if and only if every optimal plan for $X$ can be extended by a valid action to an optimal plan for $Y$. Indeed, if an optimal plan for $X$ ends in a state $s$, then extending it with an action $a$ yields an action plan for $Y$ if and only if $a$ is valid for $s$ and $Y\subseteq f(s,a)$, and the extended plan, whose length is $\cost(X)+1$, is optimal if and only if $\cost(Y) = \cost(X)+1$. Finally, we say that a vertex $X$ \emph{optimally implies} the goal if all optimal plans for $X$ are also optimal for $\STRGoal$, which holds if and only if $\cost(X) = \cost(\STRGoal)$ and $\STRGoal \subseteq s$ for every $s \in \Opt(X)$.
    
    By the definition of goal-admissibility, a sequence $(s_0,\ldots,s_\length)$ of sets of at most~$\width$ atoms is goal-admissible if and only if $s_0\subseteq\STRInit$, the tuple graph $T$ contains an arc from $s_{i-1}$ to $s_i$ for every $i\in[\length]$, and $s_\length$ optimally implies the goal. Note that all sets of such a sequence are indeed vertices of $T$, as $s_0$ is contained in the initial state and an optimal plan for $s_{i-1}$ is extended to an action plan for $s_i$. In other words, the goal-admissible sequences of width at most~$\width$ are exactly the directed paths in $T$ that lead from a subset of $\STRInit$ to a vertex optimally implying the goal.

    The rest of the algorithm is straightforward. If no reachable state contains $\STRGoal$, then the instance is unsolvable, its width is $\infty$, and we return \emph{no}. If $\STRGoal\subseteq\STRInit$, the width is $0$ and we return \emph{yes}. Otherwise, we construct the tuple graph $T$ and, by a simple graph search, check whether it contains a directed path from a subset of $\STRInit$ to a vertex optimally implying the goal. We return \emph{yes} if and only if this is the case.
    
    It remains to analyze the running time. The state space~$D_\STRInstance$ has at most $2^n$ states, and each of them has at most $|\STRActions|$ successors, so it can be generated in $2^n\cdot|\STRActions|\cdot n^{\Oh{1}}$ time. For each of the at most $2^n$ sets $X\subseteq\STRAtoms$, we obtain $\cost(X)$ and $\Opt(X)$ by inspecting every reachable state, which takes $4^n\cdot n^{\Oh{1}}$ time in total. To decide whether $T$ contains an arc from $X$ to $Y$, we try every action in each of the at most $2^n$ states of $\Opt(X)$; over all pairs of vertices, this takes $8^n\cdot|\STRActions|\cdot n^{\Oh{1}}$ time, and the final graph search fits in the same bound. Overall, the algorithm runs in $2^{\Oh{n}}\cdot|\STRActions|$ time, that is, the problem is in \FPT when parameterized by the number of atoms.
\end{proof}
}

Next, we turn to the number of actions. An instance with few actions may still have arbitrarily many atoms and, hence, a state space that is too large to be generated. Thus, the previous algorithm cannot be applied directly. The key observation is that if there are only few actions, then many atoms must occur in exactly the same actions, and such atoms can be merged without affecting the width. This preprocessing takes polynomial time and can be applied to any instance.

\begin{theorem}
    \label{thm:width:FPT:actions}
    Every planning instance can be transformed in polynomial time into a planning instance of the same width with at most $2^{2+3|\STRActions|}$ atoms and the same number of actions. Consequently, \WIDTH is fixed-parameter tractable when parameterized by the number of actions~$|\STRActions|$.
\end{theorem}
\begin{proof}
    The high-level strategy of the algorithm is, given a planning instance $\STRInstance$ with a small number of actions, to construct an equivalent instance $\STRInstance'$ whose number of \emph{representative} atoms is bounded by a function of the number of actions of $\STRInstance$. Then, we can use the algorithm from \Cref{thm:width:FPT:atoms} to solve the new instance $\STRInstance'$ in \FPT time, and, as the instances are equivalent, return the same answer for~$\STRInstance$.

    Formally, let $\STRInstance = (\STRAtoms, \STRInit, \STRActions, \STRGoal)$ be an instance of \WIDTH. We say that two atoms $p$ and $q$ are of the same \emph{type} whenever all of the following conditions are satisfied:
    \begin{enumerate}[label=(\roman*),left=5pt]
        \item $p\in \STRInit \iff q\in\STRInit$,
        \item $p\in\STRGoal \iff q\in\STRGoal$, and
        \item for every action $a\in\STRActions$, it holds that
        \begin{itemize}
            \item $p\in\STRPre(a) \iff q\in\STRPre(a)$,
            \item $p\in\STRAdd(a) \iff q\in\STRAdd(a)$, and
            \item $p\in\STRDel(a) \iff q\in\STRDel(a)$.
        \end{itemize}
    \end{enumerate}
    Overall, there are at most $2^{2 + 3|\STRActions|}$-many different types of atoms, as each type can be seen as a binary string of length $2 + 3|\STRActions|$, where the first bit indicates $p\in \STRInit$, the second bit indicates $p\in\STRGoal$, and every subsequent triple of bits corresponds to one action $a\in\STRActions$ and indicates whether $p\in\STRPre(a)$, $p\in\STRAdd(a)$, and $p\in\STRDel(a)$, respectively. We therefore partition the set of atoms according to their types, and for each type, we fix one arbitrary \emph{representative atom}. We use $R$ to denote the set of all representative atoms fixed in the previous step.

  Now, we construct an instance $\STRInstance' =
  (\STRAtoms',\STRInit',\STRActions',\STRGoal')$, where $\STRAtoms' = R$,
  $\STRInit' = \STRInit \cap R$, $\STRGoal' = \STRGoal \cap R$, and
  $\STRActions'$~contains an action $a'$ for every $a\in\STRActions$
  restricted to $R$, i.e., $\STRPre(a') = \STRPre(a) \cap R$, $\STRDel(a') =
  \STRDel(a) \cap R$, and $\STRAdd(a') = \STRAdd(a) \cap R$. We claim that
  $\width(\STRInstance) = \width(\STRInstance')$.

    We start by observing that atoms of the same type are indistinguishable in every reachable state, that is, every state~$s$ induced by an action plan in $\STRInstance$ contains either both or none of any two atoms $p$ and $q$ of the same type. This holds for $s = \STRInit$ by (i), and it is preserved by applying any action $a$, since, by (iii), $a$ either adds both $p$ and $q$, or adds none and deletes both, or affects neither of them.

    Next, for an atom $p$, let $\rho(p)\in R$ be the representative of~$p$'s type, and for a set $X\subseteq\STRAtoms$, let $\rho(X) = \{\rho(p)\mid p\in X\}$. By the observation, a state induced by an action plan contains~$X$ if and only if it contains $\rho(X)$. Hence, $X$ and $\rho(X)$ have the same optimal plans, and $X\subseteq\STRInit$ if and only if $\rho(X)\subseteq\STRInit$. Therefore, whenever $(s_0,\ldots,s_\length)$ is goal-admissible for $\STRInstance$, so is $(\rho(s_0),\ldots,\rho(s_\length))$, and since $|\rho(s_i)| \leq |s_i|$ for every $i\in[\length]_0$, it suffices to focus on sequences over~$R$.

    Further, a sequence $(a_1,\ldots,a_j)$ is an action plan in $\STRInstance$ inducing states $(t_0,\ldots,t_j)$ if and only if $(a'_1,\ldots,a'_j)$ is an action plan in $\STRInstance'$ inducing $(t_0\cap R,\ldots,t_j\cap R)$. Indeed, $t_0\cap R = \STRInit'$ and $f(t\cap R,a') = f(t,a)\cap R$ by construction, and $a$ is valid for $t_i$ if and only if $a'$ is valid for $t_i\cap R$: one direction is immediate, and if $\STRPre(a')\subseteq t_i\cap R$ and $p\in\STRPre(a)$, then $\rho(p)\in\STRPre(a')\subseteq t_i$ by (iii), and thus $p\in t_i$ by the observation. Analogously, by (ii), $\STRGoal\subseteq t_i$ if and only if $\STRGoal'\subseteq t_i\cap R$. Hence, for every $X\subseteq R$, the action plans for $X$ and for the goal in the two instances correspond one-to-one, and the correspondence preserves both the length of a plan and its extensions by a single action. Consequently, a sequence over~$R$ is goal-admissible for $\STRInstance$ if and only if it is goal-admissible for $\STRInstance'$, an action plan for the goal exists in both instances or in none, and $\STRGoal\subseteq\STRInit$ if and only if $\STRGoal'\subseteq\STRInit'$. Altogether, $\width(\STRInstance) = \width(\STRInstance')$.

    It remains to show that the algorithm runs in \FPT time. The instance $\STRInstance'$ can clearly be constructed in polynomial time. Moreover, it has $|R| \leq 2^{2+3|\STRActions|}$ atoms. Hence, we can decide it by the algorithm of \Cref{thm:width:FPT:atoms} in time $g(|\STRActions|) \cdot |\STRInstance|^\Oh{1}$ for some computable function $g$, so the problem is in \FPT when parameterized by the number of actions~$|\STRActions|$.
\end{proof}

Both algorithms from~\Cref{thm:width:FPT:atoms,thm:width:FPT:actions} above
require instances to be small overall. For instances with many atoms and many
actions, the hardness results leave little room. They dictate that neither
bounding only the width nor only the optimal plan length makes computing width
tractable. However, bounding both of them simultaneously actually does, even when
the width is bounded only implicitly.

\begin{theorem}[\appref{thm:xp}]\label{thm:xp}
    \WIDTH can be solved in polynomial time whenever the width~$\width$ and the optimal plan length~$\length$ are bounded by a constant, that is, it is in \XP when parameterized by~$(\width + \length)$. The same holds for the parameters $(\length + \PARinit + \PARadd)$ and $(\length + \PARgoal + \PARpre)$.
\end{theorem}
\begin{proofsketch}
  Let us consider some instance~$\STRInstance$ of~$\WIDTH$ for which we know that
  its width~$\width$ and the length~$\length$ of its optimal plan are bounded by
  some (positive integer) constant. We show an algorithm that runs in polynomial
  time, given the assumed bounds.

  For clean exposition, let us first describe a procedure that checks whether a
  sequence~$S = (s_0, s_1, \ldots, s_{\ell'})$, where~$s_0 \subseteq \STRInit$
  and $\ell' \leq \length$, is goal-admissible. The procedure first considers
  all states~$s_i$, $i \in [\ell'-1]_0$, of the sequence in the natural order
  and rejects a state if it contradicts goal-admissibility. Let us fix some
  state~$s_i$ to describe this part in detail. First the procedure finds all
  action plans of length at most~$\length$ that reach~$s_i$ by enumerating all
  possible plans of length at most~$\length$ and simulating them. If the
  shortest of these plans does not have length exactly~$i$, in particular, if
  there is no such plan, the procedure returns ``no.'' Otherwise, the plans of
  length exactly~$i$ reaching~$s_i$ are precisely the optimal plans for~$s_i$,
  and the procedure tests whether for every such plan there is an action
  extending it to a plan reaching the state~$s_{i+1}$. If this test fails, ``no'' is returned, otherwise the
  procedure moves to the next step.  If the procedure did not reject any of the
  states~$s_i$, $i \in [\ell'-1]_0$, then it proceeds with checking the final
  state~$s_{\ell'}$.  Specifically, the procedure checks whether all plans
  reaching~$s_{\ell'}$ are of length at least~$\ell'$ and whether there is at
  least one of precisely length~$\ell'$. Then, for all plans of length~$\ell'$
  reaching~$s_{\ell'}$, the procedure checks whether they are also plans
  for~$\STRGoal$. If all checks
  succeed, the procedure returns ``yes'' and otherwise it returns ``no.''

  The running time of the procedure is as follows. It considers~$\ell' \leq
  \length$ states. For each of them, it performs simulations, each of length at
  most~$\length$, for all plans of length at most~$\length$, of which there
  are~$(|\STRActions| + 1)^\ell$. For each such plan it additionally tries
  extending each of them (in the worst case) by all of~$|\STRActions|$~actions.
  Concluding, the procedure runs in time at most~$\ell^2(|\STRActions| +
  1)^{(\ell+1)}$.

  The full algorithm first checks a simple special case of~$\STRGoal \subseteq
  \STRInit$ and returns ``yes'' if it holds. Then, the algorithm tries all plans
  of length at most~$\length$ and returns ``no'' if no plan reaches~$\STRGoal$.
  In the opposite case, let~$\ell^*$ be the length of an optimal plan
  for~$\STRGoal$. Then, it enumerates all sequences~$(s_0, s_1,
  \ldots, s_{\ell^*})$ of width at most~$\width$, where~$s_0 \subseteq \STRInit$
  and $\ell^* \leq \length$, and runs the procedure described above for each of
  them. The algorithm returns ``yes'' if at least one invocation of the
  procedure returns ``yes''; otherwise, it returns ``no.''

  Observe that there are
  at most~$(|\STRAtoms| + 1)^\width$ different states that can be part of a
  goal-admissible sequence of width at most~$\width$. In consequence, as the length of the optimal plan is at
  most~$\length^*\leq \length$, the algorithm enumerates and checks for
  goal-admissibility at most~$(|\STRAtoms| + 1)^{\width(\length+1)}$ sequences. Using
  the established bound on the run of a single procedure invocation, the
  algorithm runs in at most~$\ell^2(|\STRActions| + 1)^{(\ell+1)}(|\STRAtoms| +
  1)^{\width(\length+1)}$~time, ignoring polynomial-time set operations, which is
  asymptotically~$\Oh{\length^2(|\STRAtoms|\cdot|\STRActions|)^{\Oh{\width\length}}}$;
  hence, the polynomial running time for constant values of the optimal plan length~$\length$
  and the width~$\width$.

  It is straightforward that the above-described algorithm essentially follows
  the definition of a goal-admissible sequence and returns ``yes'' if any such
  sequence of at most width~$\width$ is found. This concludes the proof of the
  polynomial-time solvability of~\WIDTH{} for constant values of the
  parameter~$(\length + \width)$.

  In fact, the same algorithm, with a minor technical tweak, also yields the
  other two results. We provide the full details of these extensions in the supplementary material.
\end{proofsketch}
\appendixproof{thm:xp}{
\begin{proof}
  Let us consider some instance~$\STRInstance$ of~$\WIDTH$ for which we know that
  its width~$\width$ and the length~$\length$ of its optimal plan are bounded by
  some (positive integer) constant. We show an algorithm that runs in polynomial
  time, given the assumed bounds.

  For clean exposition, let us first describe a procedure that checks whether a
  sequence~$S = (s_0, s_1, \ldots, s_{\ell'})$, where~$s_0 \subseteq \STRInit$
  and $\ell' \leq \length$, is goal-admissible. The procedure first considers
  all states~$s_i$, $i \in [\ell'-1]_0$, of the sequence in the natural order
  and rejects a state if it contradicts goal-admissibility. Let us fix some
  state~$s_i$ to describe this part in detail. First the procedure finds all
  action plans of length at most~$\length$ that reach~$s_i$ by enumerating all
  possible plans of length at most~$\length$ and simulating them. If the
  shortest of these plans does not have length exactly~$i$, in particular, if
  there is no such plan, the procedure returns ``no.'' Otherwise, the plans of
  length exactly~$i$ reaching~$s_i$ are precisely the optimal plans for~$s_i$,
  and the procedure tests whether for every such plan there is an action
  extending it to a plan reaching the state~$s_{i+1}$. If this test fails, ``no'' is returned, otherwise the
  procedure moves to the next step.  If the procedure did not reject any of the
  states~$s_i$, $i \in [\ell'-1]_0$, then it proceeds with checking the final
  state~$s_{\ell'}$.  Specifically, the procedure checks whether all plans
  reaching~$s_{\ell'}$ are of length at least~$\ell'$ and whether there is at
  least one of precisely length~$\ell'$. Then, for all plans of length~$\ell'$
  reaching~$s_{\ell'}$, the procedure checks whether they are also plans
  for~$\STRGoal$. If all checks
  succeed, the procedure returns ``yes'' and otherwise it returns ``no.''

  The running time of the procedure is as follows. It considers~$\ell' \leq
  \length$ states. For each of them, it performs simulations, each of length at
  most~$\length$, for all plans of length at most~$\length$, of which there
  are~$(|\STRActions| + 1)^\ell$. For each such plan it additionally tries
  extending each of them (in the worst case) by all of~$|\STRActions|$~actions.
  Concluding, the procedure runs in time at most~$\ell^2(|\STRActions| +
  1)^{(\ell+1)}$.

  The full algorithm first checks a simple special case of~$\STRGoal \subseteq
  \STRInit$ and returns ``yes'' if it holds. Then, the algorithm tries all plans
  of length at most~$\length$ and returns ``no'' if no plan reaches~$\STRGoal$.
  In the opposite case, let~$\ell^*$ be the length of an optimal plan
  for~$\STRGoal$. Then, it enumerates all sequences~$(s_0, s_1,
  \ldots, s_{\ell^*})$ of width at most~$\width$, where~$s_0 \subseteq \STRInit$
  and $\ell^* \leq \length$, and runs the procedure described above for each of
  them. The algorithm returns ``yes'' if at least one invocation of the
  procedure returns ``yes''; otherwise, it returns ``no.''

  Observe that there are
  at most~$(|\STRAtoms| + 1)^\width$ different states that can be part of a
  goal-admissible sequence of width at most~$\width$. In consequence, as the length of the optimal plan is at
  most~$\length^*\leq \length$, the algorithm enumerates and checks for
  goal-admissibility at most~$(|\STRAtoms| + 1)^{\width(\length+1)}$ sequences. Using
  the established bound on the run of a single procedure invocation, the
  algorithm runs in at most~$\ell^2(|\STRActions| + 1)^{(\ell+1)}(|\STRAtoms| +
  1)^{\width(\length+1)}$~time, ignoring polynomial-time set operations, which is
  asymptotically~$\Oh{\length^2(|\STRAtoms||\STRActions|)^{\Oh{\width\length}}}$;
  hence, the polynomial running time for constant values of~$\length$
  and~$\width$.

  It is straightforward that the above-described algorithm essentially follows
  the definition of a goal-admissible sequence and returns ``yes'' if any such
  sequence of at most width~$\width$ is found. This concludes the proof of the
  polynomial-time solvability of~\WIDTH{} for constant values of the
  parameter~$(\length + \width)$.

  In fact, the same algorithm, with a minor technical tweak, also yields the
  other two results, that is, polynomial-time solvability for the parameter
  combinations~$(\length + \PARinit + \PARadd)$ and~$(\length + \PARpre +
  \PARgoal)$. The mentioned tweak is to cap the input~$\width$ of~$\STRInstance$
  with a new width, $\width'$, bounded by a constant by the parameters in
  question (technically one computes~$\width'$ and lets~$\width = \min(\width,
  \width')$). Note that our algorithm deals with the case of infinite~$\width$ as
  it returns ``no'' in the first part, where it simulates all plans of
  length~$\ell$. To avoid degenerate cases, in addition to a finite length
  of~$\STRInstance$, we also assume that it is positive (our algorithm also
  recognizes this easily with an initial sanity check). In two subsequent
  paragraphs, we show how to compute the constant~$\width'$ based on the
  structural insights for~$\STRInstance$.

  To compute a constant~$\width'$ based on a constant value of~$(\length +
  \PARinit + \PARadd)$, recall that by definition in each admissible
  sequence~$(s_0, s_1, \ldots, s_{\ell'})$ of states it holds that each~$s_i$,
  $i \in [\ell']$ is reached by a plan of length~$i$. Together with the fact
  that~$s_0 \subseteq \STRInit$, we get that the largest width of any admissible
  sequence of length~$\ell'$ is $\PARinit + \ell'\PARadd$. It thus follows that
  every state of a goal-admissible sequence has at most~$\width' = \PARinit +
  \length\PARadd$ atoms, because such a sequence consists of~$\length+1$
  states; in particular, the width of~$\STRInstance$ is at most the
  constant~$\width'$.

  Finally, we deal with a constant value of the parameter~$(\length + \PARpre +
  \PARgoal)$. Consider some optimal plan~$(a_1, a_2, \ldots, a_{\ell^*})$
  for~$\STRGoal$ of length~$\ell^*$. We can construct a sequence~$\lambda
  \coloneqq (s_0, s_1, \ldots, s_{\ell^* -1}, \STRGoal)$ iteratively according
  to the following recursive formula for~$i \in [\ell^*]$: $$ s_{i-1}
  \coloneqq(s_{i} \setminus \STRAdd(a_{i})) \cup  \STRPre(a_{i}).  $$
  Let~$t_0 = \STRInit, t_1, \ldots, t_{\ell^*}$ be the states induced by this
  plan. We first observe that~$s_i \subseteq t_i$ for every~$i \in
  [\ell^*]_0$. This holds for~$i = \ell^*$, as~$\STRGoal \subseteq
  t_{\ell^*}$, and if~$s_i \subseteq t_i = (t_{i-1} \setminus \STRDel(a_i))
  \cup \STRAdd(a_i)$, then~$s_i \setminus \STRAdd(a_i) \subseteq t_{i-1}
  \setminus \STRDel(a_i)$ and, as~$a_i$ is valid for~$t_{i-1}$,
  also~$\STRPre(a_i) \subseteq t_{i-1}$; hence, $s_{i-1} \subseteq t_{i-1}$.
  In particular, $s_0 \subseteq \STRInit$, the action~$a_i$ deletes no atom
  of~$s_i \setminus \STRAdd(a_i)$, and~$(a_1, \ldots, a_i)$ is an action plan
  for~$s_i$. Consequently, for each~$s_i$, $i \in [\ell^*-1]_0$, the
  action~$a_{i+1}$ is valid for every state containing~$s_i$, and each plan
  reaching~$s_i$ can be extended by~$a_{i+1}$ to a plan
  reaching~$s_{i+1}$. Further, for each state~$s_i$, $i \in
  [\ell^*]$, its optimal plans are exactly of length~$i$; if there were a
  shorter one, we would get a shorter plan for~$\STRGoal$ by taking this optimal
  plan and extending it with the actions~$a_{i+1}$ to~$a_{\ell^*}$, in the
  natural order. Finally, because the last
  state~$s_{\ell^*} \coloneqq \STRGoal$ it is obvious that all plans
  reaching~$s_{\ell^*}$ are optimal for~$\STRGoal$. This last observation
  completes the argument showing that~$\lambda$ is goal-admissible. Note
  that the construction of~$\lambda$ starts with the last state~$\STRGoal$ and
  for each preceding state it adds at most the number of atoms equal to the
  maximum size of preconditions. Therefore, the width~$\width'$
  of~$\STRInstance$ is at most~$(\PARgoal + \length^*\PARpre) \leq (\PARgoal +
  \length\PARpre)$, which proves~$\width'$ constant, and thus completes the
  whole proof.
\end{proof}
}

The algorithm of \Cref{thm:xp} runs in polynomial time for every fixed value of the parameter, but the degree of the polynomial grows with it. By \Cref{thm:big-coW-hardness}, this is presumably unavoidable, as \WIDTH is \coWoneh even when parameterized by the width, the optimal plan length, and all the remaining parameters of \Cref{thm:xp} together.

\section{Approximation}

Given the hardness of computing the planning width exactly, a natural question is whether it can at least be approximated in polynomial time with a guaranteed error bound. Formally, an algorithm is a (multiplicative) \emph{$\alpha$-approximation} for the planning width, where~$\alpha \geq 1$ may depend on the instance, if for every solvable planning instance~$\STRInstance$ it returns a value $w \in \No$ such that
\[
    \width(\STRInstance) \leq w \leq \alpha\cdot\width(\STRInstance)\,.
\]
That is, the algorithm never underestimates the width and overestimates it by at most a factor of~$\alpha$; in particular, it must return~$0$ whenever $\width(\STRInstance) = 0$. We restrict our attention to solvable instances, as otherwise any approximation algorithm would have to distinguish finite width from infinite width, that is, to decide plan existence, which is \PSPACEc~\cite{byl:j:the-computational-complexity-of-propositional-strips-planning}.

As a warm-up, observe that a factor equal to the number of atoms is trivial to
achieve. Indeed, except in the case of~$\STRGoal \subseteq \STRInit$, which is
easy to check, the width of every instance is positive and bounded by the number
of its atoms. Consequently, an algorithm returning either~$0$ or~$|\STRAtoms|$
depending on whether~$\STRGoal \subseteq \STRInit$ yields the requested
approximation. 

\begin{observation}[\appref{obs:approx-num-atoms}]
    \label{obs:approx-num-atoms}
    There is a polynomial-time $\PARatoms$-ap\-prox\-i\-ma\-tion for the planning width of solvable planning instances.
\end{observation}
\appendixproof{obs:approx-num-atoms}{
\begin{proof}
    The algorithm returns $w = 0$ if $\STRGoal \subseteq \STRInit$, and $w = \PARatoms$ otherwise. In the first case, the width is~$0$ by definition. In the second case, let $(a_1,\ldots,a_\ell)$ be an optimal plan for~$\STRGoal$ and let $(t_0,\ldots,t_\ell)$ be its induced sequence of states. Every action plan for~$t_{i-1}$ can be extended with~$a_i$ to an action plan for~$t_i$, and no~$t_i$ has an action plan shorter than~$i$, since extending it with $a_{i+1},\ldots,a_\ell$ would yield an action plan for~$\STRGoal$ shorter than~$\ell$. Hence, the sequence $(t_0,\ldots,t_\ell)$ is goal-admissible, which gives $\width(\STRInstance) \leq \PARatoms$. Moreover, since $\STRGoal \not\subseteq \STRInit$, the last state of every goal-admissible sequence is non-empty, and thus $\width(\STRInstance) \geq 1$. Therefore, $\width(\STRInstance) \leq w \leq \PARatoms\cdot\width(\STRInstance)$.
\end{proof}
}

Unfortunately, the trivial algorithm described above is essentially the best we
can hope for.

\begin{theorem}
    Unless $\clsP = \NP$, for no $\varepsilon > 0$ there is a polynomial-time $\PARatoms^{1-\varepsilon}$-approximation for the planning width of solvable planning instances, even if the instances are delete-free and have a single initial atom and a single goal atom.
\end{theorem}
\begin{proof}
    \newcommand{\ATinit}{\ensuremath{\mathit{init}}}
    \newcommand{\ATgoal}{\ensuremath{\mathit{goal}}}
    \newcommand{\ATassigned}{\ensuremath{\mathit{assigned}}}
    \newcommand{\ATsatisfied}{\ensuremath{\mathit{satisfied}}}
    \newcommand{\ACassign}{\ensuremath{\mathit{assign}}}
    \newcommand{\ACstart}{\ensuremath{\mathit{start}}}
    \newcommand{\ACfinish}{\ensuremath{\mathit{finish}}}
    \newcommand{\optplan}{\ensuremath{p^*}}
    \newcommand{\optprefix}{\ensuremath{q^*}}
    We adapt the reduction of \citet{son-umb-hel-lip-sar:c:computing-planning-width} from the unsatisfiability of Boolean formulas. The high-level idea is as follows. The constructed instance contains two branches of the same length: a dummy branch, which can always be extended to the goal, and a branch that verifies a truth assignment, which exists only if the formula is satisfiable and which cannot be extended to the goal in time. In contrast to the original reduction, the verifying branch has $N$ different final actions, each of which misses a different atom required to reach the goal. Hence, if the formula is satisfiable, excluding all of them requires a state with~$N$ atoms, whereas otherwise a single atom suffices.
    
    Formally, let $\varepsilon \in (0,1)$ be fixed, and let~$\varphi$ be a formula in conjunctive normal form with variables $x_1,\ldots,x_n$ and clauses $C_1,\ldots,C_m$. We set $M = 2n+m+2$ and $N = \max\{M,\lceil 2^{1/\varepsilon}\rceil\}$, and construct a planning instance~$\STRInstance$ as follows. The set~$\STRAtoms$ consists of the atoms~$\ATinit$ and~$\ATgoal$, an atom~$\ATassigned_i$ for every variable~$x_i$, an atom~$\ATsatisfied_j$ for every clause~$C_j$, the atoms $v_1,\ldots,v_n$, and the atoms $d_1,\ldots,d_N$. For convenience, we let $V = \{v_1,\ldots,v_n\}$, $D = \{d_1,\ldots,d_N\}$, and $v_0 = \ATinit$. Moreover, we denote by~$A$ the set of all the $\ATassigned$ atoms, by~$S$ the set of all the $\ATsatisfied$ atoms, and, for a literal~$\lambda$, by $S_\lambda = \{\ATsatisfied_j \mid \lambda \in C_j\}$ the atoms of the clauses containing~$\lambda$. The initial state is $\STRInit = \{\ATinit\}$ and the goal state is $\STRGoal = \{\ATgoal\}$. Let us now list the actions of~$\STRInstance$, each of which is delete-free:
    \begin{cblock}
    \begin{tabular}{r|ll}
      & pre & add
      \\ \midrule
      $\ACassign_{x_i}$ & $\ATinit$ & $\ATassigned_i$, $S_{x_i}$ \\
      $\ACassign_{\neg x_i}$ & $\ATinit$ & $\ATassigned_i$, $S_{\neg x_i}$ \\
      $o_i$ & $v_{i-1}$ & $v_i$ \\
      $\ACstart$ & $v_n$ & $D$ \\
      $\ACstart^\varphi_i$ & $A \cup S$ & $V$, $D \setminus \{d_i\}$ \\
      $\ACfinish$ & $D$ & $\ATgoal$
    \end{tabular}
    \end{cblock}
    Here, the actions $\ACassign_{x_i}$, $\ACassign_{\neg x_i}$, and~$o_i$ exist for every $i \in [n]$, and the action $\ACstart^\varphi_i$ for every $i \in [N]$. This concludes the construction of~$\STRInstance$. It clearly runs in polynomial time, as~$\varepsilon$ is a constant. Moreover, the instance has $N + M \leq 2N$ atoms, and since $N^\varepsilon \geq 2 > 2^{1-\varepsilon}$, we obtain $|\STRAtoms|^{1-\varepsilon} \leq (2N)^{1-\varepsilon} < N$.
    
    Let us first make some introductory observations for~$\STRInstance$. First, every atom~$\ATassigned_i$ is added only by the two actions $\ACassign_{x_i}$ and $\ACassign_{\neg x_i}$. Hence, every action plan ending in a state that contains $A \cup S$ has length at least~$n$. Moreover, such a plan of length exactly~$n$ exists if and only if~$\varphi$ is satisfiable, since it consists of exactly one $\ACassign$ action per variable, which corresponds to a truth assignment, and its final state contains~$\ATsatisfied_j$ if and only if this assignment satisfies the clause~$C_j$. Consequently, in every action plan, at least~$n$ actions precede any action $\ACstart^\varphi_i$, and if~$\varphi$ is unsatisfiable, then at least~$n+1$ actions do.
    
    Second, consider the action plans $\optprefix \coloneqq (o_1,\ldots,o_n,\ACstart)$ and $\optplan \coloneqq (o_1,\ldots,o_n,\ACstart,\ACfinish)$. We claim that~$\optplan$ is the only action plan for~$\STRGoal$ of length at most~$n+2$; in particular, it is the only optimal plan for~$\STRGoal$. Indeed, $\ACfinish$ is the only action adding~$\ATgoal$, and it requires all atoms of~$D$. Every atom~$d_i$ is added only by~$\ACstart$ and by the actions $\ACstart^\varphi_{i'}$ with $i' \neq i$, so every action plan for~$\STRGoal$ contains, before~$\ACfinish$, the action~$\ACstart$ or two different actions $\ACstart^\varphi_i$ and $\ACstart^\varphi_{i'}$. If it contains two such actions, or one of them before~$\ACstart$, then its length is at least~$n+3$ by the first observation. Otherwise, the atom~$v_n$ required by~$\ACstart$ must have been added by~$o_n$, which in turn requires~$o_{n-1}$, and so on. Hence, the plan contains the $n+2$ actions of~$\optplan$ in exactly this order.
    
    We are now ready to show that if~$\varphi$ is unsatisfiable, then the width of~$\STRInstance$ is~$1$. In this case, no action $\ACstart^\varphi_i$ is among the first~$n+1$ actions of any action plan. Therefore, for every $j \in [n]$, the only optimal plan for~$\{v_j\}$ is $(o_1,\ldots,o_j)$, and the only optimal plan for~$\{d_1\}$ is~$\optprefix$. Together with the second observation, we obtain that the sequence $(\{\ATinit\},\{v_1\},\ldots,\{v_n\},\{d_1\},\{\ATgoal\})$ is goal-admissible, which concludes the proof for this direction.
    
    In the opposite direction, we show that if~$\varphi$ is satisfiable, then the width of~$\STRInstance$ is at least~$N$. Note first that, by the same arguments as above, $\optprefix$ is the only optimal plan for~$D$, so the sequence $(\{\ATinit\},\{v_1\},\ldots,\{v_n\},D,\{\ATgoal\})$ is goal-admissible and the width of~$\STRInstance$ is finite. Now, let $(s_0,\ldots,s_\ell)$ be an arbitrary goal-admissible sequence. Since $\ATgoal \notin \STRInit$, we have $\ell \geq 1$. Let~$r$ be an optimal plan for~$s_{\ell-1}$. By admissibility, $r$ can be extended with a single action to an optimal plan for~$s_\ell$, which is, by goal-admissibility, also an optimal plan for~$\STRGoal$, that is, the plan~$\optplan$. Thus $r = \optprefix$, which means that~$\optprefix$ is the only optimal plan for~$s_{\ell-1}$ and that the optimal plans for~$s_{\ell-1}$ have length~$n+1$. For the sake of contradiction, assume that $d_i \notin s_{\ell-1}$ for some $i \in [N]$. By the first observation, there is an action plan of length~$n$ ending in a state that contains $A \cup S$. Extending it with~$\ACstart^\varphi_i$ yields an action plan of length~$n+1$ whose final state contains $\{\ATinit\} \cup V \cup (D \setminus \{d_i\})$, that is, all atoms of the final state of~$\optprefix$ except~$d_i$. Hence, it is an optimal plan for~$s_{\ell-1}$ different from~$\optprefix$, a contradiction. Consequently, $D \subseteq s_{\ell-1}$, and the width of~$\STRInstance$ is at least~$N$.
    
    To conclude, assume that there is a polynomial-time $|\STRAtoms|^{1-\varepsilon}$-approximation algorithm for the planning width of solvable delete-free instances. If~$\varphi$ is unsatisfiable, it returns for~$\STRInstance$ a value of at most $|\STRAtoms|^{1-\varepsilon} < N$, and if~$\varphi$ is satisfiable, it returns a value of at least~$N$. Hence, it decides the satisfiability of~$\varphi$ in polynomial time, which implies $\clsP = \NP$.
\end{proof}

In fact, the reduction shows more than the theorem states. In particular, it is \NPh to distinguish solvable delete-free instances of width~$1$ from those whose width is at least half of the number of their atoms.

\section{Discussion}

What do our results mean for width-based planning? Computing the exact width of individual instances is out of reach in general, and knowledge about width is likely to keep coming from bounds for entire domains, proven by hand~\cite{lip-gef:c:width-and-serialization-of-classical-planning-problems} or, as suggested by \citet{son-umb-hel-lip-sar:c:computing-planning-width}, computed by a framework that generalizes over the instances of a domain. Approximation with guarantees does not help either, but, as \citet{son-umb-hel-lip-sar:c:computing-planning-width} point out, the delete relaxation offers a precedent: computing the optimal relaxed plan length~$h^+$ is \NPh~\cite{byl:j:the-computational-complexity-of-propositional-strips-planning}, yet heuristics derived from it are central to planning~\cite{bon-gef:j:planning-as-heuristic-search,hof-neb:j:the-ff-planning-system}. In the same way, our results leave ample room for estimates of width that come without guarantees but work well in practice. On the theoretical side, the restrictions studied in this paper are purely syntactic, and it remains open whether structural restrictions, most notably on the causal graph~\cite{bra-dom:j:structure-and-complexity-in-planning-with-unary-operators,gim-jon:j:the-complexity-of-planning-problems-with-simple-causal-graphs,kat-dom:j:new-islands-of-tractability-of-cost-optimal-planning,che-gim:j:causal-graphs-and-structurally-restricted-planning}, make width easier to compute.

\section*{Acknowledgments}
This work was partially supported by the European Union under the project
Robotics and advanced industrial production
(reg.~no.~CZ.02.01.01/00/22\_008/0004590) and by the National Science Centre,
Poland, UMO-2025/58/A/ST6/00371. This work was also funded by NAWA, the Polish
National Agency for Academic Exchange (agreement
no.~BPN/PPO/2025/1/00067/U/00001) and by the National Science Centre, Poland
(reg.~no.~2026/05/1/ST6/00005).

\bibliography{references}

\begin{thebibliography}{34}
\providecommand{\natexlab}[1]{#1}

\bibitem[{Amir and Engelhardt(2003)}]{ami-eng:c:factored-planning}
Amir, E.; and Engelhardt, B. 2003.
\newblock Factored Planning.
\newblock In Gottlob, G.; and Walsh, T., eds., \emph{Proceedings of the 18th International Joint Conference on Artificial Intelligence, {IJCAI}~'03}, 929--935. Morgan Kaufmann.

\bibitem[{Arnborg, Corneil, and Proskurowski(1987)}]{arn-cor-pro:j:complexity-of-finding-embeddings-in-a-k-tree}
Arnborg, S.; Corneil, D.~G.; and Proskurowski, A. 1987.
\newblock Complexity of Finding Embeddings in a $k$-Tree.
\newblock \emph{SIAM Journal on Algebraic Discrete Methods}, 8(2): 277--284.

\bibitem[{B{\"{a}}ckstr{\"{o}}m et~al.(2012)B{\"{a}}ckstr{\"{o}}m, Chen, Jonsson, Ordyniak, and Szeider}]{bac-che-jon-ord-sze:c:the-complexity-of-planning-revisited}
B{\"{a}}ckstr{\"{o}}m, C.; Chen, Y.; Jonsson, P.; Ordyniak, S.; and Szeider, S. 2012.
\newblock The Complexity of Planning Revisited: {A} Parameterized Analysis.
\newblock In Hoffmann, J.; and Selman, B., eds., \emph{Proceedings of the 26th {AAAI} Conference on Artificial Intelligence, {AAAI}~'12}, 1735--1741. Palo Alto, {CA}, {USA}: {AAAI} Press.

\bibitem[{B{\"{a}}ckstr{\"{o}}m et~al.(2015)B{\"{a}}ckstr{\"{o}}m, Jonsson, Ordyniak, and Szeider}]{bac-jon-ord-sze:j:a-complete-parameterized-complexity-analysis-of-bounded-planning}
B{\"{a}}ckstr{\"{o}}m, C.; Jonsson, P.; Ordyniak, S.; and Szeider, S. 2015.
\newblock A Complete Parameterized Complexity Analysis of Bounded Planning.
\newblock \emph{Journal of Computer and System Sciences}, 81(7): 1311--1332.

\bibitem[{Bodlaender(1996)}]{bod:j:a-linear-time-algorithm-for-finding-tree-decompositions-of-small-treewidth}
Bodlaender, H.~L. 1996.
\newblock A Linear-Time Algorithm for Finding Tree-Decompositions of Small Treewidth.
\newblock \emph{{SIAM} Journal on Computing}, 25(6): 1305--1317.

\bibitem[{Bonet and Geffner(2001)}]{bon-gef:j:planning-as-heuristic-search}
Bonet, B.; and Geffner, H. 2001.
\newblock Planning as Heuristic Search.
\newblock \emph{Artificial Intelligence}, 129(1-2): 5--33.

\bibitem[{Bonet and Geffner(2024)}]{bon-gef:j:general-policies-subgoal-structure-and-planning-width}
Bonet, B.; and Geffner, H. 2024.
\newblock General Policies, Subgoal Structure, and Planning Width.
\newblock \emph{Journal of Artificial Intelligence Research}, 80: 475--516.

\bibitem[{Brafman and Domshlak(2003)}]{bra-dom:j:structure-and-complexity-in-planning-with-unary-operators}
Brafman, R.~I.; and Domshlak, C. 2003.
\newblock Structure and Complexity in Planning with Unary Operators.
\newblock \emph{Journal of Artificial Intelligence Research}, 18: 315--349.

\bibitem[{Brafman and Domshlak(2006)}]{bra-dom:c:factored-planning-how-when-and-when-not}
Brafman, R.~I.; and Domshlak, C. 2006.
\newblock Factored Planning: How, When, and When Not.
\newblock In \emph{Proceedings of the 21st National Conference on Artificial Intelligence, {AAAI}~'06}, 809--814. {AAAI} Press.

\bibitem[{Buss and Goldsmith(1993)}]{bus-gol:j:nondeterminism-within-p}
Buss, J.~F.; and Goldsmith, J. 1993.
\newblock Nondeterminism Within {P}.
\newblock \emph{{SIAM} Journal on Computing}, 22(3): 560--572.

\bibitem[{Bylander(1994)}]{byl:j:the-computational-complexity-of-propositional-strips-planning}
Bylander, T. 1994.
\newblock The Computational Complexity of Propositional {STRIPS} Planning.
\newblock \emph{Artificial Intelligence}, 69(1-2): 165--204.

\bibitem[{Chen and Gim{\'{e}}nez(2007)}]{che-gim:c:act-local-think-global-width-notions-for-tractable-planning}
Chen, H.; and Gim{\'{e}}nez, O. 2007.
\newblock Act Local, Think Global: Width Notions for Tractable Planning.
\newblock In Boddy, M.~S.; Fox, M.; and Thi{\'{e}}baux, S., eds., \emph{Proceedings of the 17th International Conference on Automated Planning and Scheduling, {ICAPS}~'07}, 73--80. {AAAI Press}.

\bibitem[{Chen and Gim{\'{e}}nez(2010)}]{che-gim:j:causal-graphs-and-structurally-restricted-planning}
Chen, H.; and Gim{\'{e}}nez, O. 2010.
\newblock Causal Graphs and Structurally Restricted Planning.
\newblock \emph{Journal of Computer and System Sciences}, 76(7): 579--592.

\bibitem[{Corr{\^{e}}a and Seipp(2022)}]{cor-sei:c:best-first-width-search-for-lifted-classical-planning}
Corr{\^{e}}a, A.~B.; and Seipp, J. 2022.
\newblock Best-First Width Search for Lifted Classical Planning.
\newblock In Kumar, A.; Thi{\'{e}}baux, S.; Varakantham, P.; and Yeoh, W., eds., \emph{Proceedings of the 32nd International Conference on Automated Planning and Scheduling, {ICAPS}~'22}, 11--15. Palo Alto, {CA}, {USA}: {AAAI} Press.

\bibitem[{Cygan et~al.(2015)Cygan, Fomin, Kowalik, Lokshtanov, Marx, Pilipczuk, Pilipczuk, and Saurabh}]{cyg-fom-kow-lok-mar-pil-pil-sau:b:parameterized-algorithms}
Cygan, M.; Fomin, F.~V.; Kowalik, {\L}.; Lokshtanov, D.; Marx, D.; Pilipczuk, M.; Pilipczuk, M.; and Saurabh, S. 2015.
\newblock \emph{Parameterized Algorithms}.
\newblock Cham: Springer.
\newblock ISBN 978-3-319-21274-6.

\bibitem[{Downey and Fellows(1995)}]{dow-fel:j:fixed-parameter-tractability-and-completeness-basic-results}
Downey, R.~G.; and Fellows, M.~R. 1995.
\newblock Fixed-Parameter Tractability and Completeness {I:} Basic Results.
\newblock \emph{{SIAM} Journal on Computing}, 24(4): 873--921.

\bibitem[{Downey and Fellows(2013)}]{dow-fel:b:fundamentals-of-parameterized-complexity}
Downey, R.~G.; and Fellows, M.~R. 2013.
\newblock \emph{Fundamentals of Parameterized Complexity}.
\newblock Texts in Computer Science. London: Springer.
\newblock ISBN 978-1-4471-5558-4.

\bibitem[{Downey, Fellows, and Stege(1997)}]{dow-fel-ste:c:parameterized-complexity-a-framework-for-systematically-confronting-computational-intractability}
Downey, R.~G.; Fellows, M.~R.; and Stege, U. 1997.
\newblock Parameterized Complexity: {A} Framework for Systematically Confronting Computational Intractability.
\newblock In \emph{Proceedings of a {DIMACS} Workshop on Contemporary Trends in Discrete Mathematics: From {DIMACS} and {DIMATIA} to the Future}, volume~49 of \emph{{DIMACS} Series in Discrete Mathematics and Theoretical Computer Science}, 49--99. {DIMACS/AMS}.

\bibitem[{Fellows et~al.(2009)Fellows, Hermelin, Rosamond, and Vialette}]{fel-her-ros-via:j:on-the-parameterized-complexity-of-multiple-interval-graph-problems}
Fellows, M.~R.; Hermelin, D.; Rosamond, F.~A.; and Vialette, S. 2009.
\newblock On the Parameterized Complexity of Multiple-Interval Graph Problems.
\newblock \emph{Theoretical Computer Science}, 410(1): 53--61.

\bibitem[{Fikes and Nilsson(1971)}]{fik-nil:j:strips-a-new-approach-to-the-application-of-theorem-proving-to-problem-solving}
Fikes, R.~E.; and Nilsson, N.~J. 1971.
\newblock {STRIPS:} {A} New Approach to the Application of Theorem Proving to Problem Solving.
\newblock \emph{Artificial Intelligence}, 2(3-4): 189--208.

\bibitem[{Freuder(1982)}]{fre:j:a-sufficient-condition-for-backtrack-free-search}
Freuder, E.~C. 1982.
\newblock A Sufficient Condition for Backtrack-Free Search.
\newblock \emph{Journal of the {ACM}}, 29(1): 24--32.

\bibitem[{Gim{\'{e}}nez and Jonsson(2008)}]{gim-jon:j:the-complexity-of-planning-problems-with-simple-causal-graphs}
Gim{\'{e}}nez, O.; and Jonsson, A. 2008.
\newblock The Complexity of Planning Problems With Simple Causal Graphs.
\newblock \emph{Journal of Artificial Intelligence Research}, 31: 319--351.

\bibitem[{Gottlob et~al.(2016)Gottlob, Greco, Leone, and Scarcello}]{got-gre-leo-sca:c:hypertree-decompositions-questions-and-answers}
Gottlob, G.; Greco, G.; Leone, N.; and Scarcello, F. 2016.
\newblock Hypertree Decompositions: Questions and Answers.
\newblock In Milo, T.; and Tan, W., eds., \emph{Proceedings of the 35th {ACM} {SIGMOD-SIGACT-SIGAI} Symposium on Principles of Database Systems, {PODS}~'16}, 57--74. New York, {NY}, {USA}: {ACM}.

\bibitem[{Gottlob, Leone, and Scarcello(2002)}]{got-leo-sca:j:hypertree-decompositions-and-tractable-queries}
Gottlob, G.; Leone, N.; and Scarcello, F. 2002.
\newblock Hypertree Decompositions and Tractable Queries.
\newblock \emph{Journal of Computer and System Sciences}, 64(3): 579--627.

\bibitem[{Hoffmann and Nebel(2001)}]{hof-neb:j:the-ff-planning-system}
Hoffmann, J.; and Nebel, B. 2001.
\newblock The {FF} Planning System: {Fast} Plan Generation Through Heuristic Search.
\newblock \emph{Journal of Artificial Intelligence Research}, 14: 253--302.

\bibitem[{Katz and Domshlak(2008)}]{kat-dom:j:new-islands-of-tractability-of-cost-optimal-planning}
Katz, M.; and Domshlak, C. 2008.
\newblock New Islands of Tractability of Cost-Optimal Planning.
\newblock \emph{Journal of Artificial Intelligence Research}, 32: 203--288.

\bibitem[{Kronegger, Pfandler, and Pichler(2013)}]{kro-pfa-pic:c:parameterized-complexity-of-optimal-planning}
Kronegger, M.; Pfandler, A.; and Pichler, R. 2013.
\newblock Parameterized Complexity of Optimal Planning: {A} Detailed Map.
\newblock In Rossi, F., ed., \emph{Proceedings of the 23rd International Joint Conference on Artificial Intelligence, {IJCAI}~'13}, 954--961. {IJCAI/AAAI}.

\bibitem[{Lipovetzky and Geffner(2012)}]{lip-gef:c:width-and-serialization-of-classical-planning-problems}
Lipovetzky, N.; and Geffner, H. 2012.
\newblock Width and Serialization of Classical Planning Problems.
\newblock In Raedt, L.~D.; Bessiere, C.; Dubois, D.; Doherty, P.; Frasconi, P.; Heintz, F.; and Lucas, P. J.~F., eds., \emph{Proceedings of the 20th European Conference on Artificial Intelligence, {ECAI}~'12}, volume 242 of \emph{Frontiers in Artificial Intelligence and Applications}, 540--545. {IOS} Press.

\bibitem[{Lipovetzky and Geffner(2017)}]{lip-gef:c:best-first-width-search-exploration-and-exploitation-in-classical-planning}
Lipovetzky, N.; and Geffner, H. 2017.
\newblock Best-First Width Search: {Exploration} and Exploitation in Classical Planning.
\newblock In Singh, S.; and Markovitch, S., eds., \emph{Proceedings of the 31st {AAAI} Conference on Artificial Intelligence, {AAAI}~'17}, 3590--3596. Palo Alto, {CA}, {USA}: AAAI Press.

\bibitem[{Niedermeier(2006)}]{nie:b:invitation-to-fixed-parameter-algorithms}
Niedermeier, R. 2006.
\newblock \emph{Invitation to Fixed-Parameter Algorithms}.
\newblock Oxford University Press.
\newblock ISBN 978-0-19-856607-6.

\bibitem[{Pietrzak(2003)}]{pie:j:on-the-parameterized-complexity-of-the-fixed-alphabet-shortest-common-supersequence-and-longest-common-subsequence-problems}
Pietrzak, K. 2003.
\newblock On the Parameterized Complexity of the Fixed Alphabet Shortest Common Supersequence and Longest Common Subsequence Problems.
\newblock \emph{Journal of Computer and System Sciences}, 67(4): 757--771.

\bibitem[{Rosa and Lipovetzky(2024)}]{ros-lip:c:count-based-novelty-exploration-in-classical-planning}
Rosa, G.; and Lipovetzky, N. 2024.
\newblock Count-Based Novelty Exploration in Classical Planning.
\newblock In Endriss, U.; Melo, F.~S.; Bach, K.; Diz, A. J.~B.; Alonso{-}Moral, J.~M.; Barro, S.; and Heintz, F., eds., \emph{Proceedings of the 27th European Conference on Artificial Intelligence, {ECAI}~'24}, volume 392 of \emph{Frontiers in Artificial Intelligence and Applications}, 4181--4189. {IOS} Press.

\bibitem[{Singh et~al.(2021)Singh, Lipovetzky, Ram{\'{\i}}rez, and Segovia{-}Aguas}]{sin-lip-ram-seg:c:approximate-novelty-search}
Singh, A.; Lipovetzky, N.; Ram{\'{\i}}rez, M.; and Segovia{-}Aguas, J. 2021.
\newblock Approximate Novelty Search.
\newblock In Biundo, S.; Do, M.; Goldman, R.; Katz, M.; Yang, Q.; and Zhuo, H.~H., eds., \emph{Proceedings of the 31st International Conference on Automated Planning and Scheduling, {ICAPS}~'21}, 349--357. Palo Alto, {CA}, {USA}: {AAAI} Press.

\bibitem[{Song et~al.(2026)Song, Umboh, Helmert, Lipovetzky, and Sardiña}]{son-umb-hel-lip-sar:c:computing-planning-width}
Song, J.; Umboh, S.~W.; Helmert, M.; Lipovetzky, N.; and Sardiña, S. 2026.
\newblock Computing Planning Width: {How} Hard Is It, Really?
\newblock In Coles, A.; Ruml, W.; Saisubramanian, S.; Botea, A.; and Gerevini, A., eds., \emph{Proceedings of the 36th International Conference on Automated Planning and Scheduling, {ICAPS}~'26}, 304--312. Washington, {DC}, {USA}: AAAI Press.

\end{thebibliography}

\clearpage
\appendix
   
\section*{Supplementary Material}
\appendixProofText

\end{document}